\pdfoutput=1
\documentclass[letterpaper]{article}
\usepackage[preprint]{aaai2027}
\usepackage[hyphens]{url}
\usepackage{graphicx}
\usepackage{natbib}
\usepackage{caption}
\usepackage{algorithm}
\usepackage{algorithmic}

\usepackage{booktabs}

\usepackage{amsmath,amssymb,amsthm,mathtools}

\newtheorem{theorem}{Theorem}
\newtheorem{lemma}{Lemma}
\newtheorem{proposition}{Proposition}
\newtheorem{corollary}{Corollary}
\newtheorem{assumption}{Assumption}
\newtheorem{remark}{Remark}
\newcommand{\E}{\mathbb{E}}
\newcommand{\Var}{\mathrm{Var}}
\renewcommand{\Pr}{\mathbb{P}}
\newcommand{\grad}{\nabla_{\theta}}
\newcommand{\logit}{\mathrm{logit}}

\title{Which Way Does the Bias Go?\\
The Implied Objectives of Reward-Dependent Sampling in RLVR}
\author{
    Xiangyu Zhang
}
\affiliations{
   Department of Applied Mathematics and Statistics, Johns Hopkins University\\
   Baltimore, MD 21218, USA \\
    xzhan344@jh.edu
}

\begin{document}

\maketitle

\begin{abstract}
Reward-dependent sampling is widely used in reinforcement learning
with verifiable rewards (RLVR) to avoid uninformative rollout groups,
yet its implied objective often remains unclear. In this paper, we introduce an implied-objective calculus that maps sampling
procedures and gradient estimators to their implied prompt-level
objectives.
Under binary rewards and group-mean centering, we prove that
dynamic refill, as used in DAPO, preserves the relative prompt weights
of the underlying estimator up to a global scaling factor. Although
refill retains prompts of intermediate difficulty more frequently,
this shift is exactly offset by the conditional gradients of the
retained groups.
We further show that a broad class of fixed-size estimators can
realize only polynomial prompt weights, ruling out exact realization
of logarithmic and log-odds objectives.
To overcome this limitation, we propose \emph{stopped-sum}, an adaptive
estimator that samples until both reward outcomes appear and sums
the gradient contributions of all sampled rollouts using a
predictable baseline.
Without a rollout cap, stopped-sum exactly induces the objective
$\logit(p)-p$. A finite cap smoothly limits the emphasis on
prompts with extreme success probabilities, providing interpretable
control over the implied objective through the rollout budget.
Experiments with Qwen2.5-Math-1.5B on GSM8K and MATH levels 3--5
validate the predicted sampling and gradient allocation.
Under a hard rollout cap, stopped-sum improves benchmark pass@1
over GRPO under both training distributions, maintains pass@32
on three of five benchmarks, and significantly improves it on one.
A fixed-size control on MATH500 attributes most of the pass@1
gain to the predictable baseline, with the remaining gain associated with
adaptive stopping.
\end{abstract}

\section{Introduction}\label{sec:intro}

Reinforcement learning with verifiable rewards (RLVR) has become a practical approach for improving mathematical and programmatic reasoning in language models \citep{guo2025deepseekr1,shao2024deepseekmath}. Prominent methods such as Group Relative Policy Optimization (GRPO) avoid training a separate critic model by estimating
advantages from the relative rewards of responses sampled for each prompt \citep{shao2024deepseekmath}. However, this mechanism provides no group-relative learning signal when all responses receive the same reward, since the centered advantages vanish. Such degenerate groups become increasingly common as prompts approach either complete mastery or persistent failure, wasting rollout computation. A natural response is to let observed rewards guide the estimator or the data collection process: virtual rewards create nonzero gradients within homogeneous groups \citep{he2026advantage}. For example, decoupled clip and dynamic sampling policy optimization (DAPO) discards groups whose responses all agree and refills the batch
with newly sampled prompts \citep{yu2025dapo}.
Reinforce-Ada adaptively allocates rollouts and downsamples each response
pool to a fixed-size update group, motivating nonlinear prompt objectives
that emphasize harder prompts \citep{reinforceada2025}.
Other methods reweight prompts according to their estimated success
rates \citep{heckel2026asymm}.

However, these interventions can systematically alter the expected policy
update by changing which prompts contribute and how strongly they are
weighted. Prior work has analyzed finite-group advantage bias, token-level
importance-ratio bias, and the objectives induced by fixed-sample weighting
schemes \citep{groupbias2026,zhang2026rethinking,davisrecht2025,
zheng2026rl2ml}, but not the objective induced when observed rewards
decide whether to continue sampling and which groups to retain
\citep{reinforceada2025,ar3po2025}. This leaves a basic question:

\emph{What objective is induced when observed rewards govern sampling and selection?} The answer cannot be inferred from the distribution of selected prompts
alone. A prompt's expected contribution depends jointly on how likely its
group is to be selected and on the conditional gradient carried by the group
when selected.

In this paper, we answer this question with a \emph{stopped-sum}
estimator that converts reward-dependent computation directly into a
prompt weight. For each prompt, we sample until both reward outcomes have
been observed or a rollout cap is reached, retain every rollout collected
before stopping, use a baseline fixed before sampling begins, and sum the
resulting gradient contributions. These choices make the expected number
of collected rollouts exactly equal to the weight assigned to the prompt
in the expected policy update. With $N$ the stopping time and $b_s$ the
predictable baseline, Wald's identity gives $\mathbb{E}\left[\sum_{i=1}^N\left(r_i-b_s\right) \nabla_\theta \log \pi_\theta\left(\tau_i \mid s\right)\right]=\mathbb{E}\left[N \mid p_s\right] \nabla_\theta p$. Thus, for this unnormalized sum, expected computation is exactly the realized prompt weight. Without
a cap, stopping once both reward outcomes have appeared yields
\(
  \E[N\mid p]
  =
  \frac{1}{p(1-p)}-1,
\)
which induces the objective $\logit(p)-p$, where $\logit(p)=\log\bigl(p/(1-p)\bigr)$. This exact correspondence distinguishes the stopped-sum update from
adaptive samplers that discard, downsample, or normalize the collected
rollouts.

This construction does more than provide an alternative implementation:
it expands the class of prompt weights that can be realized exactly. For
a broad class of estimators built from $n$ independent rollouts, with
coefficients measurable in the rewards, the realizable prompt weights
are precisely the polynomials of degree at most $n-1$. The weights
associated with logarithmic and log-odds objectives are nonpolynomial,
so no estimator in this class with a finite fixed group size can
implement them exactly. Adaptive stopping crosses this realizability boundary by
encoding the prompt weight in the expected sample count. This advantage holds only without a rollout cap.
Under a finite cap, prompt weights remain polynomial,
and adaptive stopping changes how rollouts are allocated
across prompts rather than expanding the class of realizable weights.

Beyond realizability and rollout caps, our theoretical analysis of reward-dependent sampling mechanisms shows how each procedure reshapes the implied objective. Under binary rewards and group-mean advantages, refill preserves the relative prompt weights of the underlying estimator exactly, even as it changes batch composition, variance computation, and global scale. Pool downsampling, which keeps only a subset of the sampled responses, introduces selection bias. Plug-in reweighting scales each prompt's update using a weight computed from an estimate of $p$. Estimating and clipping these weights introduces additional distortion,
with the largest errors occurring precisely on the nearly unsolved and nearly solved prompts that the method seeks to emphasize. A baseline computed from the current stopped group becomes coupled to the stopping event and attenuates the expected gradient. Stopped sums provide the constructive contrast: they alter the objective deliberately while making the resulting prompt weight and implied objective exactly identifiable.

We test these theoretical predictions across synthetic simulations,
training traces, and downstream benchmarks. Synthetic simulations verify
the analytic gradient identities within Monte Carlo error, while training
traces confirm the predicted stopping times, rollout allocation, and
shifts in prompt composition under dynamic refill. When training on GSM8K
and MATH L3--5 and evaluating on five competition benchmarks, these
theoretical distinctions carry over to downstream performance: dynamic
refill matches its underlying estimator, whereas downsampling
underperforms due to its mismatched implied objective. Under a 30k
rollout cap, stopped-sum improves benchmark pass@1 over GRPO on both
training distributions as well as sampled GSM8K accuracy. A fixed-size
control shows that most of this gain comes from the predictable keep-all
baseline---which preserves contributions even from uniform-reward
groups---with adaptive stopping contributing a smaller additional pass@1
boost. Overall, our findings underscore that both how rollouts are
sampled and how they enter the update shape RLVR optimization, offering a
principled basis for analyzing and designing estimators.

\subsection{Contributions}

We make the following contributions:
\begin{itemize}
    \item A calculus of implied objectives (Proposition~\ref{prop:scalarform})
    that separates composition, weighting, variance, and computation, and
    reads the realized objective off any sampling and update procedure;
    \item An exactness result: a stopped-sum estimator that retains every rollout and uses a predictable baseline exactly realizes a capped log-odds objective, with the rollout budget controlling tail emphasis and a simple reweighting enabling broader objective control;
    \item A realizability boundary for fixed group sizes with
    reward-measurable coefficients, plus a comparison of the implied objectives of refill, downsampling, plug-in reweighting, and baselines
    entangled with stopping;
    \item Validation from synthetic identities to training at matched
    budget on two training distributions, GSM8K and MATH Levels 3--5,
    with a control that separates the predictable baseline from stopping.
\end{itemize}

\section{Related Work}\label{sec:related}

\subsection{Bias analyses in critic-free RLVR}

GRPO \citep{shao2024deepseekmath} replaces PPO's learned critic
\citep{schulman2017ppo} with normalization within a sampled response
group. Subsequent work has analyzed difficulty and length bias
\citep{liu2025drgrpo}, token- and sequence-level importance ratios
\citep{zheng2025gspo,zhang2026rethinking}, conditioning and curvature
effects of group-relative normalization
\citep{groupbias2026,whygrponorm2026}, and variance reduction through
alternative baselines \citep{shrinkage2025,williams1992,ahmadian2024rloo}.
Other work shows that grouping also affects token-level credit assignment
\citep{wu2026rethinking}. These analyses primarily take the sampled group
as given and study the estimator computed from it. We study an upstream
question: how reward-dependent continuation and selection determine which
groups contribute to the update and with what expected prompt weight.

\subsection{Implied objectives of fixed-size weighting}

Closest in spirit, \citet{davisrecht2025} express the expected update of
fixed-size reward-weighted estimators as $w(p)\,\grad p$, connect
weighting rules to their implied objectives, characterize the
polynomial objectives achievable by such estimators, and provide
an exact sampling scheme for $\log p$.
Related work develops finite-rollout surrogates connecting
reinforcement learning and maximum likelihood
\citep{zheng2026rl2ml,maxrl2026}, while pass@$k$ optimization induces
the weight $k(1-p)^{k-1}$ \citep{walder2025pkpo}.
Thus, the scalar representation itself is not new.
Our work differs from prior work in three key respects.
(i)~Proposition~\ref{prop:scalarform} generalizes the scalar
representation to reward-adapted selection, stopping, and random
rollout counts, where the expected prompt weight depends jointly on
selection probabilities and conditional gradients, yielding
the refill neutrality result in Proposition~\ref{prop:dapo}.
(ii)~Theorem~\ref{thm:impossibility} establishes the converse for the
fixed-$n$ reward-measurable class: such estimators can realize only
the polynomial weights of degree at most $n-1$, so these polynomials
are exactly the realizable set.
This limitation is illustrated by the truncated weight of
\citet{maxrl2026}.
(iii)~To overcome this limitation, we construct a keep-all
stopped-sum estimator with a predictable baseline that exactly
induces the objective $\logit(p)-p$ under the uncapped stopping rule,
without downsampling or plug-in weights.
Together, these results establish the limits of fixed-size
estimation and demonstrate how sequential adaptivity enables
exact realization of nonpolynomial weights, in line with
the classical sequential-estimation results of
\citet{gms1946} and \citet{degroot1959}.

\subsection{Reward-dependent adaptive sampling}

Existing methods use rewards to alter either rollout allocation or the
groups entering the update. DAPO refills batches after discarding uniform
groups \citep{yu2025dapo}; Reinforce-Ada adaptively enlarges response pools
before downsampling and plug-in reweighting \citep{reinforceada2025};
AR3PO reuses adaptively collected responses \citep{ar3po2025}; and other
methods allocate group sizes or prompt weights using estimated success
rates \citep{hora2026,sgpo2026,heckel2026asymm}. Group-max recentering and virtual rewards instead create signal
within otherwise degenerate groups
\citep{gradstarv2026,he2026advantage} by modifying the reward signal rather than the sampling weights
and are therefore not evaluated in this work. Reinforce-Ada explicitly frames adaptive sampling through nonlinear prompt
objectives, which is closest to our viewpoint. Our construction realizes
weights differently: stopped-sum retains every sampled rollout and encodes
the prompt weight in the expected stopping time, rather than estimating
and applying the weight post hoc.

\section{Setup}\label{sec:setup}

Prompts $s \sim \mathcal{D}$. Given $s$, the policy $\pi_\theta$ generates
rollouts $\tau \overset{\mathrm{iid}}{\sim} \pi_\theta(\cdot \mid s)$ with a
binary verifiable reward $r(\tau) \in \{0,1\}$; write $p_s(\theta) = \Pr(r = 1 \mid s)$,
$q_s = p_s(1-p_s) = \sigma_s^2$, and per-prompt objective
$J_s(\theta) = p_s(\theta)$. The score identity
$\E[\nabla\log\pi_\theta(\tau)] = 0$ gives, for any baseline $b$ fixed before
the group is drawn,
\begin{equation}\label{eq:pg}
\grad p_s \;=\; \E\big[(r(\tau) - b)\,\nabla\log\pi_\theta(\tau)\big].
\end{equation}
GRPO \citep{shao2024deepseekmath} samples a fixed group of $G$ rollouts per
prompt and sets $A_i = (r_i - \bar r)/(\hat\sigma + \varepsilon)$.
When all $G$ rewards coincide (probability $p_s^G + (1-p_s)^G$;
$69$--$75\%$ of groups on saturated data), every $A_i = 0$ and the
group contributes no gradient.

\begin{assumption}\label{as:reg}
$\E\|\nabla\log\pi_\theta(\tau)\|^2 < \infty$, and rollouts used for a
gradient step are drawn from the same $\pi_\theta$ being differentiated
(on-policy; one update per generation batch).
\end{assumption}

\begin{assumption}[Predictable baseline]\label{as:pred}
The baseline $b_s$ is measurable with respect to information available
\emph{before} the current group is sampled (e.g.\ a running per-prompt
estimate from previous steps). In particular $b_s$ is never the current
group's mean.
\end{assumption}

\begin{proposition}[Scalar form under reward-adapted sampling]
\label{prop:scalarform}
Draw rollouts i.i.d.\ from $\pi_\theta(\cdot \mid s)$; let $U$ collect
independent randomness (external noise, predictable baselines); let $N$
be a stopping time with $\E[N] < \infty$; let
$\widehat g_s = \sum_{i \le N} c_i(r_{1:N}, U)\,\nabla\log\pi_\theta(\tau_i)$
with bounded coefficients measurable in $(r_{1:N}, U)$. Under
Assumption~\ref{as:reg}, $\E[\widehat g_s] = w(p_s)\,\grad p_s$ with
$w(p) = q^{-1}\,\E[\sum_{i \le N} c_i\,(r_i - p)]$: every
reward-measurable weighting, selection, or stopping rule obeys this
scalar form; reward-\emph{external} statistics (length penalties) void
the hypothesis. Proof: Appendix~G.0.
\end{proposition}

\paragraph{Scope of the assumptions.}
We focus on binary rewards, where uniformly rewarded
groups occur frequently, unlike in continuous-reward settings.
The binary-reward and group-mean-centering assumptions are
specific to the log-odds objective and refill neutrality.
The exactness of stopped sums follows from Wald's identity
and does not require binary rewards, provided its conditions
are satisfied. Appendix~G extends our prompt-weight analysis
to rewards with $K$ distinct levels.

\section{Method: Stopped Groups and Their Implied Objective}\label{sec:method}

\subsection{The stopping rule}\label{sec:rule}

Fix $c$ rollouts per generation call and a per-prompt rollout budget $B = Mc$, a multiple of $c$. For each prompt, repeatedly draw $c$ rollouts and stop after the first call for which the accumulated rewards contain both a success and a failure ("mixed"), or after the budget is exhausted. Formally, define
\begin{equation}\label{eq:stopping}
\begin{aligned}
T &=
\inf\left\{
j \geq 1 :
\text{the first } jc \text{ rewards are mixed}
\right\},\\
N &= \min(cT,\, B).
\end{aligned}
\end{equation}
with the convention $\inf\varnothing=\infty$, so $N = B$ when no
mixed pool appears within the budget. The event $\{N \leq n\}$ is
determined by the first $n$ rewards, so $N$ is a stopping time with
$N \leq B$ almost surely.

\subsection{Unbiasedness}

Given the above stopping rule~\eqref{eq:stopping}, the \emph{stopped-sum
estimator} accumulates the baseline-centered score over every
collected rollout.

\begin{lemma}[Stopped-sum unbiasedness]\label{lem:wald}
Under Assumptions~\ref{as:reg}--\ref{as:pred}, with
$\widehat S_s = \sum_{i=1}^{N} (r_i - b_s)\,\nabla\log\pi_\theta(\tau_i)$,
\begin{equation}
\E\big[\widehat S_s\big] \;=\; w_{c,B}(p_s)\,\grad p_s,
\qquad w_{c,B}(p) := \E[N].
\end{equation}
\end{lemma}

Each condition rules out a distinct source of bias: \emph{Summing} rather than averaging, because $1/N$ depends on the stopped rewards.
\emph{Using a predictable baseline} avoids coupling the baseline to the rewards that determine the stopping time. The coupling, known from inverse sampling
\citep{haldane1945}, reduces the expected gradient magnitude by up to 12\% in our simulations. Finally, \emph{retaining every rollout} avoids selection bias
arising from outcome-dependent subselection.

\begin{lemma}[Closed-form weights]\label{lem:weights}
For the stopping rule~\eqref{eq:stopping}, with $a = 1-p$ and $q = pa$,
\begin{equation}\label{eq:wcb}
\begin{aligned}
w_{c,B}(p) &= c\Big[1 + \sum_{j=1}^{B/c-1}\big(p^{jc} + a^{jc}\big)\Big],\\
w_{1,\infty}(p) &= \frac{1-q}{q}.
\end{aligned}
\end{equation}
\end{lemma}

\subsection{The implied objective}\label{sec:implied}

The expected update identifies an objective whenever it takes the form
$w(p_s)\,\grad p_s$: if $w$ has antiderivative $W$, then
\begin{equation}\label{eq:chain}
w\bigl(p_s(\theta)\bigr)\,\grad p_s(\theta)
=
\grad W\bigl(p_s(\theta)\bigr)
\end{equation}
by the chain rule. For stopped-sum the weight $\E[N \mid p_s]$ is
induced by the stopping rule as a function of the true $p_s$, so
identity~\eqref{eq:chain} holds exactly for the expected reward
gradient, with no plug-in estimate treated as constant.

\begin{theorem}[Stop-at-mixed induces a capped log-odds objective]
\label{thm:logit}
Under Assumptions~\ref{as:reg}--\ref{as:pred}, let
$\widehat g = |\mathcal S|^{-1}\sum_{s\in\mathcal S}\widehat S_s$
be the batch estimator normalized by the number of prompts. For the
uncapped rule with $c=1$,
\begin{equation}
\E[\widehat g]
=
\grad\,\E_s
\left[
\logit\bigl(p_s(\theta)\bigr)-p_s(\theta)
\right],
\end{equation}
under the standard integrability and interchange conditions. For
finite chunk size $c$ and total rollout budget $B$, the expected
reward-gradient component satisfies
\begin{equation}
\E[\widehat g]
=
\grad\,\E_s
\left[
W_{c,B}\bigl(p_s(\theta)\bigr)
\right],
\end{equation}
where
\begin{equation}\label{eq:Wcb}
W_{c,B}(p)
=
c\,p
+
c\sum_{j=1}^{B/c-1}
\frac{
p^{jc+1}-(1-p)^{jc+1}
}{
jc+1
}.
\end{equation}
Its derivative recovers the capped stopping-time weight,
$W_{c,B}'(p) = w_{c,B}(p)$ with $c \leq w_{c,B}(p) \leq B$, so the
finite-budget objective matches the uncapped log-odds objective where
the cap rarely binds and replaces its divergent tail slope with a
finite slope bounded by $B$.
\end{theorem}

\paragraph{Estimator versus deployed loss.}
Theorems~\ref{thm:logit} and~\ref{thm:dial} characterize the
stopped-sum estimator $\widehat S_s$, which sums the gradient
contributions of all rollouts, as implemented in our
\emph{exact-sum} arm. The deployed loss additionally uses KL
regularization, clipping, AdamW, and GRPO-style averaging over
tokens and rollouts. Group averaging introduces a reward-dependent
normalization by $N_s$, altering the effective prompt weights
so that the update generally no longer corresponds to a single
objective (Appendix~G.8).
Two results remain exact regardless of the loss: the expected
rollout count $\E[N_s] = w_{c,B}(p_s)$ and refill neutrality.
Empirically, the distinction is small: the exact-sum arm
stays within 2 percentage points of the deployed loss on
all four validation and test metrics (Table~\ref{tab:wave1}).

\paragraph{Interpretation.}
Theorem~\ref{thm:logit} has three implications. First, tail preference
is part of the implied objective rather than an accident of adaptive
sampling: uncapped with $c=1$, $w_{1,\infty}(p) = 1/\sigma^2 - 1$ with $\sigma^2 = p(1-p)$,
so the weight scales as the inverse Bernoulli variance, realized
through expected computation rather than through division by a noisy
group statistic.
Second, relative to the uniform objective $W(p)=p$, which maximizes average accuracy and weights every prompt equally, the log-odds objective
upweights nearly unsolved and nearly solved prompts.
Third, since
$w_{c,B}(p) \leq B$, a larger budget follows the uncapped weighting
farther into the tails, so $B$ is both a compute constraint and an
interpretable control over the implied objective.

\begin{theorem}[Objective dial]\label{thm:dial}
Let $\mathcal F_0$ denote the information available before the current
group is sampled, and let $\widehat u_s$ be $\mathcal F_0$-measurable.
Under Assumptions~\ref{as:reg}--\ref{as:pred},
\begin{equation}
\E\!\left[
\widehat u_s \widehat S_s
\,\middle|\,
\mathcal F_0
\right]
=
\widehat u_s\,w_{c,B}(p_s)\,\grad p_s.
\end{equation}
In particular, the predictable plug-in
$\widehat u_s = 1/w_{c,B}(\widehat p_s)$, where $\widehat p_s$ estimates
$p_s$ from earlier steps, yields the conditional
expected update
$\bigl(w_{c,B}(p_s)/w_{c,B}(\widehat p_s)\bigr)\grad p_s$, which
converges to the uniform reward-gradient objective as
$\widehat p_s \to p_s$; a fixed constant $C>0$ rescales the dial
without changing the objective. In practice we use the plug-in
dial.
\end{theorem}

\subsection{Algorithm}
\label{sec:algo}

For each prompt, the algorithm reads a predictable baseline $b_s$,
draws $c$ rollouts per generation call until the pooled rewards are
mixed or the budget is exhausted, and accumulates every collected
rollout into the stopped sum $\widehat S_s$ of Lemma~\ref{lem:wald};
the baseline is updated only after this sum is formed, and the
optional dial multiplies $\widehat S_s$ by $1/w_{c,B}(\widehat p_s)$.
The trained loss then applies the normalizations shared by all methods. Appendix~G gives the pseudocode and implementation.

\subsection{Why adaptivity expands realizability}
\label{sec:impossibility}

Can the prompt weights induced by stopped-sum be realized using a
fixed group of rollouts? Consider $n$ rollouts and external randomness
$U$ independent of the group, and let $\mathcal A_n$ be the class of
estimators
$\widehat g_\theta = \sum_{i \le n} c_i(r_{1:n},U)\,
\nabla_\theta\log\pi_\theta(\tau_i)$
with bounded coefficients that may depend on the observed binary
rewards and $U$ but not directly on $\theta$. Call a policy family
\emph{rich} if
$\mathcal P = \{p(\theta) \in (0,1) : \grad p(\theta) \neq 0\}$
contains infinitely many distinct success probabilities.

\begin{theorem}[Fixed-$n$ realizability]\label{thm:impossibility}
Fix $n$ and a rich policy family. An estimator in $\mathcal A_n$ satisfies
\begin{equation}
\E[\widehat g_\theta]
=
w\bigl(p(\theta)\bigr)\,
\nabla_\theta p(\theta)
\end{equation}
for every $\theta$ if and only if $w$ agrees on $\mathcal P$ with a
polynomial of degree at most $n-1$.
\end{theorem}

\emph{Proof sketch.} Conditioning on the rewards reduces each score
to $(r_i-p)\,\grad p/q$, so the expected update is
$q^{-1}P(p)\,\grad p$ with $\deg P\le n{+}1$; $P$ vanishes at
$p=0,1$, forcing $P=qR$ with $\deg R\le n-1$. Conversely,
Bernstein-basis coefficients such as $c_1=\psi(r_{2:n})\,r_1$ realize
any such polynomial (full proof: Appendix~G.0).

\begin{corollary}[Stopping expands realizability]
\label{cor:impossible}
For every finite $n$, no estimator in $\mathcal A_n$ realizes the
stopped-sum weight $w_{1,\infty}(p) = 1/(p(1-p)) - 1$ on a rich policy
family. By contrast, the adaptive estimator of
Lemma~\ref{lem:wald} realizes this weight exactly, with finite expected
compute for every $p\in(0,1)$. Adaptive stopping therefore expands the
class of prompt objectives that can be represented exactly.
\end{corollary}

The separation established by Theorem~\ref{thm:impossibility}
applies only to the uncapped rule. To bound computational cost,
our experiments impose a finite rollout cap, under which $w_{c,B}$
is a polynomial of degree $B-c$ (Eq.~\ref{eq:wcb}) and can be
realized exactly by a fixed-size estimator with $n \ge B-c+1$
rollouts. Adaptive stopping thus offers an advantage in compute
allocation rather than weight realizability: stopped-sum uses
11.3 rollouts per prompt on average (ranging from 8 to 24),
whereas a fixed-size estimator requires at least 17 rollouts
per prompt to realize the same weight.

\subsection{Implied objectives of existing methods}
\label{sec:atlas}

The implied-objective calculus separates changes in retained-prompt
composition from changes in expected gradient weights. We first show that DAPO-style refill preserves relative prompt weights. Table~\ref{tab:atlas} summarizes the main methods.

\begin{table*}[t]
\centering
\footnotesize
\begin{tabular}{
p{0.36\textwidth}
p{0.25\textwidth}
p{0.31\textwidth}
}
\toprule
Method
&
Implied weight $w(p)$
&
Implied objective $W(p)$
\\
\midrule

GRPO without $1/\hat\sigma$
&
$G-1$
&
$(G-1)p$
\\
\addlinespace

DAPO-style refill
&
$\displaystyle\frac{w_0(p)}{\bar m(\theta)}$
&
$W_0(p)^\dagger$
\\
\addlinespace

Reinforce-Ada balanced downsampling
&
$\displaystyle\frac{G}{2}\left(\frac{1}{q}-2\right)$
&
$\displaystyle\frac{G}{2}\left(\logit(p)-2p\right)$
\\
\addlinespace

Stopped-sum (uncapped, $c=1$)
&
$\displaystyle\frac{1}{q}-1$
&
$\logit(p)-p$
\\
\addlinespace

Stopped-sum (capped)
&
$w_{c,B}(p)$
&
$W_{c,B}(p)$
\\

\bottomrule
\end{tabular}

\par\smallskip
\begin{minipage}{0.98\textwidth}
\footnotesize
\emph{Notes.}
$^\dagger$For DAPO-style refill, $w_0$ and $W_0$ denote the
weight and objective of the underlying group-mean-centered
estimator. Refill preserves
the expected gradient direction up to the
policy-dependent factor $1/\bar m(\theta)$.
The Reinforce-Ada result assumes an exactly balanced group
and the true $p$ as baseline.
For capped stopped-sum, $c$ and $B$ denote the chunk size
and rollout cap, respectively.
\end{minipage}
\caption{
Implied prompt weights and objectives of unnormalized-sum
estimators under binary rewards, where $G$ is the fixed group
size, $p$ is the prompt success probability, and $q=p(1-p)$.
The implied weight $w(p)$ determines each prompt's contribution
to the expected gradient, with $W'(p)=w(p)$.
}
\label{tab:atlas}
\end{table*}

\begin{proposition}[DAPO-style refill preserves relative prompt weights]
\label{prop:dapo}
Draw $s\sim\mathcal D$ and a fixed-$G$ rollout group for $s$; let
$X_s$ be the group estimator, $M$ the event that the group is mixed,
$m(p_s) = \Pr(M \mid s)$, and
$\bar m(\theta) = \E_{s\sim\mathcal D}[m(p_s)]$. Group-mean centering gives
$X_s\mathbf 1_{M^c} = 0$ pointwise, hence
$m(p_s)\,\E[X_s \mid s, M] = \E[X_s \mid s]$, and the expected
update per retained group is
\begin{equation}
\E[X_s\mid M]
=
\frac{1}{\bar m(\theta)}
\E_{s\sim\mathcal D}
\left[
\E[X_s\mid s]
\right].
\end{equation}
Thus, refill preserves the relative prompt weights of the underlying
fixed-$G$ estimator and changes its expected update only by the global
factor $1/\bar m(\theta)$.
\end{proposition}

Refill keeps a prompt's group with probability $m(p_s)$, but a kept
group's expected gradient is $\E[X_s\mid s]/m(p_s)$, so the two factors
cancel. Which prompts are kept therefore does not by itself determine
the implied objective. The result needs refill and centering to use the
same reward, and a length penalty, as in the official DAPO recipe,
breaks it. Even then, the factor $1/\bar m(\theta)$ changes during
training and can shift the balance between the reward and KL terms, so
training dynamics need not match. Stopped-sum, by contrast, keeps every
rollout and changes prompt weights on purpose, through $\E[N \mid p]$.

\begin{table*}[t]
\centering\footnotesize
\setlength{\tabcolsep}{4pt}\renewcommand{\arraystretch}{0.95}
\begin{tabular}{lrrcccc}
\toprule
Arm & steps & rollouts & val greedy & val sampled & test greedy & test sampled \\
\midrule
Base (pre-RL) & --- & --- & 0.158 & 0.354 & 0.118 & 0.362 \\
GRPO & 470 & 30.1k & 0.860 & 0.794 & 0.726 & 0.672 \\
DAPO-DS & 380 & 31.8k & \textbf{0.864} & 0.768 & 0.716 & 0.690 \\
RA-balance & 235 & 33.6k & 0.862 & 0.692 & 0.724 & 0.642 \\
Stopped-sum (ours, hard 30k cap) & 332 & 30.0k & 0.840 & \textbf{0.830} & 0.712 & \textbf{0.726} \\
\quad exact-sum aggregation & 310 & 30.0k & 0.834 & 0.810 & 0.712 & 0.720 \\
\quad + scale-matched uniform dial & 326 & 30.0k & 0.814 & \textbf{0.830} & \textbf{0.740} & 0.712 \\
Fixed-EMA control (hard 30k cap) & 468 & 30.0k & 0.836 & 0.814 & 0.706 & 0.706 \\
\bottomrule
\end{tabular}
\caption{Answer accuracy on the GSM8K validation and test splits. Rows with a hard $30\mathrm{k}$ rollout cap stop once the number of
generated rollouts, counted before downsampling, reaches $30\mathrm{k}$;
DAPO-DS and RA-balance were sized by step count.}
\label{tab:wave1}
\end{table*}

\section{Experiments}\label{sec:experiments}

We first check whether the predicted weights hold in both simulation and real training
runs. We then train each method under a matched rollout budget and
compare accuracy. We compare stopped-sum with GRPO, DAPO-DS (DAPO's
discard-and-refill step), and RA-balance (Reinforce-Ada's balanced
downsampling). Each baseline is implemented as a mechanism in our
trainer, not as the full published system. Ablations then locate the source of stopped-sum's gains. The
fixed-EMA control keeps the predictable baseline, an exponential
moving average (EMA) of each prompt's past rewards, but samples a fixed
group of $G{=}8$ rollouts instead of stopping. Theory-driven ablations
vary the rollout budget, the stopping rule, and the objective weighting
(the uniform dial).
Full definitions are in Appendix~A.3.

\subsection{Synthetic exactness and estimator measurements}
\label{sec:exp-synth}

\textbf{Controlled verification of exactness.}
We first evaluate the estimator independently of model training
using a single-parameter Bernoulli policy. With $200{,}000$ Monte Carlo
replications at each success probability $p$, the average stop-at-mixed
update matches the theoretical gradient in Theorem~\ref{thm:logit}
across the full range of prompt difficulties, both with and without
a rollout cap. As a negative control, replacing the predictable
baseline with the stopped group mean reduces the update magnitude
by up to $12\%$, with both the magnitude and pattern of reduction
matching theoretical predictions.

\textbf{Measurements on real rollouts.}
We then check the stopping rule and its predicted rollout count in a training run (stopped-sum on GSM8K, no
hard cap). All 3,360 groups
stop as the rule prescribes. Early in training, the
average rollout count per prompt matches the predicted $\E[N]$
within $5\%$ across the central difficulty range (mean deviation
$2.3\%$).

\begin{figure*}[t]
\centering
\includegraphics[width=0.90\textwidth]{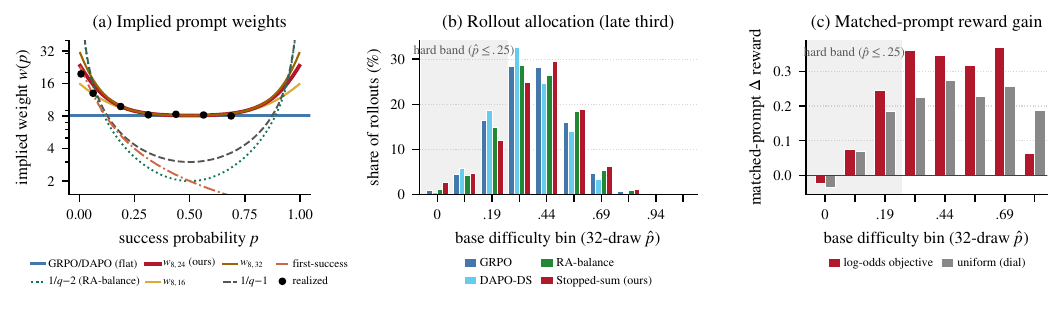}
\caption{\textbf{Implied objectives in theory and practice.}
(a)~Theoretical prompt weights $w(p)$ across sampling methods
(curves) and empirical weights from a stopped-sum run (dots).
The RA-balance curve omits its constant factor $G/2$.
(b)~Rollout allocation across base-model difficulty bins during
the final third of training, with hard prompts
($\hat p \le 0.25$) shaded.
(c)~Reward improvement on prompts observed in both early and
late training under the log-odds and uniform objectives
(Theorem~\ref{thm:dial}), with the sampler held fixed.}
\label{fig:mechanism}
\end{figure*}

Figure~\ref{fig:mechanism}b shows the resulting allocation of computation. Stopped-sum assigns $2.7\%$ of late-training rollouts to prompts that are never solved, compared with $1.0\%$ under GRPO. DAPO instead selects away from these prompts, assigning only $0.3$--$0.5\%$ of its rollouts to them, consistent with refill neutrality. RA-balance trains on a balanced subset of 8 rollouts per
prompt, discarding $55\%$ of what it generates at twice GRPO's time per
step.

\subsection{End-to-end training at matched rollout budget}\label{sec:exp-e2e}

\begin{table*}[t]
\centering\footnotesize
\setlength{\tabcolsep}{4pt}\renewcommand{\arraystretch}{0.95}
\begin{tabular}{lccccc}
\toprule
Arm & MATH500 & AMC23 & Minerva & OlympiadB. & AIME24 \\
 & ($n{=}500$) & ($40$) & ($272$) & ($581$) & ($30$) \\
\midrule
Base (pre-RL) & .276\,/\,.884 & .162\,/\,.875 & .081\,/\,.449 & .122\,/\,.601 & .022\,/\,.267 \\
GRPO & .382\,/\,.916 & .227\,/\,.775 & .111\,/\,.493 & .164\,/\,.599 & .026\,/\,\textbf{.367} \\
RA-balance & .345\,/\,.902 & .190\,/\,.800 & .096\,/\,.460 & .146\,/\,.589 & .028\,/\,.267 \\
Fixed-EMA control (hard 30k cap) & .438\,/\,.920 & .253\,/\,.800 & .145\,/\,.493 & .188\,/\,.642 & .039\,/\,.300 \\
Stopped-sum (ours, no hard cap) & .439\,/\,.912 & .255\,/\,.850 & .136\,/\,.511 & .188\,/\,\textbf{.647} & .027\,/\,.333 \\
Stopped-sum (ours, hard 30k cap) & \textbf{.463}\,/\,.914 & \textbf{.275}\,/\,.875 & \textbf{.150}\,/\,.478 & \textbf{.202}\,/\,.635 & .033\,/\,.200 \\
\bottomrule
\end{tabular}
\caption{Competition benchmark results measured by pass@1 and pass@32 using 32 samples per problem (Ave@32 $\equiv$ pass@1). Bold indicates the best pass@1. The pass@1 ordering under the uncapped setting remains consistent across seeds on all sufficiently powered benchmarks.}
\label{tab:bench}
\end{table*}

\textbf{Setup.} We use Qwen2.5-Math-1.5B \citep{yang2024qwen25math} and GSM8K \citep{cobbe2021gsm8k} as our controlled experimental setting, and repeat the experiments on MATH Levels 3--5 \citep{hendrycks2021math}. All arms run in one trainer stack with identical data, generation,
rewards, and evaluation, using the defaults $B{=}24$, $c{=}8$,
$G{=}8$, and LoRA adapters \citep{hu2021lora}. For fair comparison, we evaluate all methods in this
single setup rather than against published
results obtained under different training data and evaluation
protocols (e.g., Reinforce-Ada trains on OpenR1-Math).

\textbf{Evaluation.} We measure answer accuracy on 500-prompt validation and test splits held out from the training data, both with greedy decoding, which always picks the most likely token, and with sampling from the training decoder (temperature 0.8). Benchmarks are evaluated using the unbiased pass@$k$ estimator
\citep{chen2021codex} with 32 samples per problem at temperature
1.0, where Ave@32 coincides with pass@1. Here pass@$k$ is the probability that at least one of $k$ sampled answers is correct, and pass@1 is the average accuracy of a single sample.
This evaluation protocol is applied to five mathematical reasoning
benchmarks: MATH500 \citep{lightman2024verify},
AMC23 \citep{maa2023amc}, Minerva \citep{lewkowycz2022solving},
OlympiadBench \citep{he2024olympiadbench}, and AIME24
\citep{maa2024aime}, with answer correctness determined using
Math-Verify.
Confidence intervals use a paired problem-level
bootstrap with $20{,}000$ resamples.

Table~\ref{tab:wave1} summarizes the accuracy results on GSM8K.
DAPO-DS and RA-balance generate $6\%$ and $12\%$ more rollouts
than GRPO, respectively, while uncapped stopped-sum consumes
40.3k rollouts. To ensure comparable computational budgets,
we focus our main comparisons on the hard-cap setting. All methods improve greedy accuracy over the base model by roughly 70 percentage points. Validation greedy accuracy is
similar across group-mean arms (0.860--0.864) and slightly
lower across predictable-baseline arms (0.814--0.840).
In particular, DAPO-DS closely tracks GRPO, consistent with Proposition~\ref{prop:dapo}. The methods differ more clearly in sampled accuracy.
At equal generated rollout budgets, stopped-sum outperforms GRPO on both validation and test sets
(0.830/0.726 vs.\ 0.794/0.672), at a small cost in greedy accuracy. In contrast, RA-balance achieves competitive greedy
accuracy but the lowest sampled accuracy (0.692/0.642), consistent with its failure to realize the intended prompt weights and its discarded rollouts.

Table~\ref{tab:bench} summarizes the benchmark results,
with confidence intervals conditional on the trained checkpoints.
Without a hard cap, stopped-sum improves pass@1 over GRPO on
all four sufficiently powered benchmarks (all except AIME24,
whose 30 problems are too few to detect gains of a few points), by 5.7 percentage
points on MATH500 (CI: $[+4.8,+6.7]$), 2.4 on OlympiadBench,
2.5 on Minerva, and 2.8 on AMC23.
Pass@32 remains largely unchanged on near-saturated benchmarks
and improves by 4.8 percentage points on OlympiadBench
(CI: $[+1.9,+7.8]$), the largest and least saturated benchmark.
Under the hard cap, AIME24 pass@32 falls below GRPO at seed 42
but ties it at seed 1234.

Compared with RA-balance, stopped-sum achieves higher pass@1
on all four sufficiently powered benchmarks, by up to 9.5
percentage points, and higher pass@32 on two.
RA-balance also performs significantly worse than GRPO in
pass@1 across all four benchmarks.
Under the hard 30k rollout cap, stopped-sum achieves even
larger gains over GRPO (0.463 vs.\ 0.382 on MATH500),
with statistically significant pass@1 improvements on all
four sufficiently powered benchmarks.
These results indicate that the gains persist even when
the rollout budget is strictly controlled.

\paragraph{Validation on a harder training distribution.} Retraining stopped-sum, GRPO, and RA-balance on MATH L3--5
preserves the benchmark pass@1 ordering across all four
sufficiently powered benchmarks (0.434, 0.373, and 0.339 on MATH500).
However, sampled validation and test accuracies are comparable
across methods, as stopped-sum allocates part
of its budget to never-solved prompts that yield near-zero
expected reward gradients.
Compared with GRPO, stopped-sum achieves lower greedy accuracy
on validation but higher greedy accuracy on test.
The MATH500 gain cannot be explained solely by fewer truncated
answers, although decoding may also play a role. More details are in Appendices~C and~E.

\paragraph{Ablation results.}
Averaged over seeds, stopped-sum improves
MATH500 pass@1 over GRPO by 8.8 percentage points, of which
5.5 are attributable to the predictable baseline and 3.3
(CI $[+2.7,+3.9]$) are associated with adaptive stopping.
OlympiadBench shows a similar pattern, while pass@32 does not
differ significantly between fixed-EMA and stopped-sum.
On GSM8K, fixed-EMA also matches stopped-sum's sampled accuracy. The predictable baseline thus accounts for most of the gain.
However, differences in learning-rate schedules prevent us from fully isolating
the effect of stopping (Appendix~A.2).

To test whether the gains depend on a particular objective, we vary the rollout budget, the stopping rule, and the objective weighting. Under the 30k rollout cap, varying $B \in \{16,24,32\}$ yields sampled accuracies of 0.818/0.830/0.790 on validation
and 0.722/0.726/0.730 on test, compared with GRPO's
0.794/0.672. First-success stopping, which stops at the first correct answer and induces a $\log p$ objective, also improves over GRPO
(0.838/0.710). The gains are therefore not specific to a
particular budget or stopping rule, and do not establish
the optimality of the log-odds objective.
Reweighting by $1/w_{c,B}(\hat p)$ toward the uniform objective, with the sampler, budget, and seed fixed, reduces sampled accuracy by
9.0 and 11.8 points on validation and test (three-seed means 10.2
and 11.1, Appendix~C.5).
Since $w_{8,24} \in [8,24]$, this reweighting substantially
reduces the overall gradient scale.
Rescaling by a predetermined constant $C{=}8.81$ reduces
the gap to 0.0 and 1.4 points while still outperforming GRPO
(Table~\ref{tab:wave1}).
This suggests that the performance drop primarily reflects
gradient scale rather than objective shape, although the
comparison uses one seed and different learning-rate schedules.

\section{Discussion and Limitations}
Our analysis has several limitations that motivate future work.
First, uncapped stopped-sum can be computationally expensive for
prompts with extreme success probabilities.
Our theoretical results concern rollouts sampled from the current
policy, leaving extensions to rollout reuse for future work.
Moreover, the realizability boundary
(Theorem~\ref{thm:impossibility}) applies only to estimators with
reward-dependent coefficients. Incorporating additional information may expand the class of realizable objectives. Second, our experiments primarily use Qwen2.5-Math-1.5B with LoRA.
In a matched experiment with Llama-3.2-3B-Instruct, training rewards remain flat across methods, preventing meaningful performance comparisons, although rollout allocation still
agrees with theoretical predictions (Appendix~H). Finally, training uses temperature 0.8 with top-$p$ and top-$k$
sampling, while gradients are computed under the untruncated
policy. This mismatch limits the exact correspondence between
the theoretical objective and the deployed update, although
all methods share the same sampling configuration.
Understanding how temperature, sampling truncation, and policy entropy affect the implied objective remains an open question.

\bibliography{aaai2027}

\clearpage
\twocolumn[{\centering\LARGE\bfseries Technical Appendix\par\vspace{1.5em}}]
This appendix provides the complete experimental configuration
(Appendix~A), the full validation and test results (Appendix~B), the
complete benchmark evaluation with uncertainty quantification
(Appendix~C, including the fixed-$G$ predictable-baseline control
that separates the baseline from stopping (C.6), decoding diagnostics
(C.7), and benchmark results by initial difficulty (C.8)), the objective-dial experiment in detail (Appendix~D), the
estimator measurement studies (Appendix~E), reproducibility notes on
protocol pitfalls we encountered and fixed (Appendix~F), the proofs of
the main-paper results together with the derivations behind Table~\ref{tab:atlas},
algorithm pseudo-code, and the implementation correspondence for the
deployed loss (Appendix~G), and the Llama
family check (Appendix~H). Theorem and
proposition references (``Theorem~1'', ``the dial theorem'', etc.) refer
to the main paper.

\section{A.\ Full Experimental Setup}

\subsection{A.1\ Settings, models, and data}

\paragraph{Controlled setting (main analysis).}
Qwen2.5-Math-1.5B (base) trained on GSM8K
\citep{cobbe2021gsm8k}: 2{,}000 training prompts and 500/500
validation/test prompts drawn disjointly from the train split with a
fixed seed. GSM8K is used \emph{as a controlled environment} for
systematic estimator analysis, not as a claim of RLVR
representativeness: it is cheap enough to afford every arm, multiple
seeds, matched-budget replications, and the theory-driven ablations.

\paragraph{Harder-distribution validation.}
The same base model trained on MATH levels 3--5
\citep{hendrycks2021math}: 1{,}956 training prompts (the full L3--5
train pool; no curation, see A.1.1), 500/500 validation/test.
Only the training distribution changes relative to the controlled
setting; model, budget, protocol, and evaluation are held fixed.

\paragraph{Answer convention and scoring.}
All runs use the model's native \texttt{boxed} convention (the prompt
requests \verb|\boxed{...}|; the reward extracts the \emph{last}
brace-balanced boxed expression). GSM8K rewards use exact numeric match;
MATH rewards use \texttt{math-verify} on the pre-extracted boxed
expression (symbolic golds are \$-wrapped before parsing). Under a
\emph{mismatched} convention the measured ``difficulty'' is a format
detector, not a capability measure: the same rollouts score $0.006$
under a \texttt{\#\#\#\#} convention vs.\ $0.293$ under boxed, a
$50\times$ artifact that any cross-paper comparison of adaptive-sampling
methods must control for.

\subsubsection{A.1.1\ Base-policy difficulty profiles}
Each training prompt is scored with 32 independent draws from the base
policy under the \emph{training} sampling configuration (temperature
$0.8$, top-$p$ $0.9$, top-$k$ $50$, completion cap 1024), giving
$\hat p = k/32$ per prompt.

\begin{table}[h]
\centering\small
\begin{tabular}{lcc}
\toprule
$\hat p$ bin & GSM8K & MATH L3--5 \\
\midrule
$\hat p = 0$ (unsolved)      & 1.4\%  & 11.2\% \\
$(0, .25]$                   & 12.9\% & 23.0\% \\
$(.25, .5]$                  & 47.1\% & 34.1\% \\
$(.5, .75]$                  & 26.0\% & 27.2\% \\
$(.75, .97)$                 & 12.6\% & 4.5\%  \\
$\hat p \ge .97$ (saturated) & 0.0\%  & 0.1\%  \\
\midrule
mean / median $\hat p$ & $.391$ / $.375$ & $.374$ / $.406$ \\
\bottomrule
\end{tabular}
\caption{32-draw base-policy difficulty profiles of the two training
pools (Qwen2.5-Math-1.5B, boxed convention). Both are healthy, with
essentially no saturated mass and a substantial informative band, so
\emph{neither pool is curated}: every arm trains on the full pool, and
per-difficulty analyses stratify post-hoc on these bins.}
\label{tab:app-difficulty}
\end{table}

\subsection{A.2\ Training configuration (all arms)}
\begin{table}[h]
\centering\footnotesize\setlength{\tabcolsep}{3pt}
\begin{tabular}{ll}
\toprule
base model & Qwen2.5-Math-1.5B (base) \\
adaptation & LoRA \citep{hu2021lora}: $r{=}16$, $\alpha{=}32$ \\
optimizer / lr & AdamW, $5{\times}10^{-6}$, cosine (Tab.~\ref{tab:app-sched}) \\
KL coefficient $\beta$ & $0.03$ (reference = base policy) \\
grad-norm clip & $0.5$ \\
batch geometry & 2 GPUs $\times$ 8 rows $\times$ 4 accum. \\
 & $=$ 8 prompt-groups ($G{=}8$) / step \\
sampling & temp.\ $0.8$, top-$p$ $.9$, top-$k$ $50$ \\
prompt / completion caps & 512 / 1024 tokens \\
stopping rule & chunk $c{=}8$, budget $B{=}24$ \\
\bottomrule
\end{tabular}
\caption{Shared training configuration. All arms run in a single trainer
stack: data order, generation, reward parsing, logging, and evaluation
are identical, so differences attribute to the estimator.
The rollouts are drawn from the tempered, top-$p$/top-$k$-truncated
sampler, whereas the gradients use the untempered $\log\pi_\theta$; G.8
discusses what this does to the theory.}
\label{tab:app-config}
\end{table}

Seed 42 is the reference seed for every arm; seeds 1234 and 2718 are
used for the replication arms of Appendix~C.5 and the control of
Appendix~C.6. Each training run uses
$2\times$A100-80GB on RHEL~8 (the fixed-EMA control of C.6:
$2\times$H200).

\paragraph{Learning-rate schedules.} The
arms used two schedules, recorded in each run's launch arguments and
listed in Table~\ref{tab:app-sched}. The learning rate follows a linear
warmup and then a cosine decay over the scheduled horizon. Because the
hard-30k arms stop at the rollout cap, often well before the scheduled
horizon, the horizon sets how far the learning rate has decayed when
training stops.

\begin{table}[h]
\centering\scriptsize
\setlength{\tabcolsep}{2pt}
\begin{tabular}{lcc}
\toprule
arm (seeds) & warmup/horizon & steps run \\
\midrule
\multicolumn{3}{l}{\emph{GSM8K}}\\
GRPO (42, 1234), GRPO w/o $\sigma$ & 20/470 & 470 \\
DAPO-DS; RA-balance (42, 1234) & 20/380; 20/235 & 380; 235 \\
Stopped, no hard cap (42, 1234) & 20/420 & 420 \\
$B{=}16$, $B{=}32$, first-succ., Dr.GRPO & 20/470 & 300--468 \\
Fixed-EMA (42, 1234, 2718) & 20/470 & 468 \\
Stopped, hard cap (42) & 100/470 & 332 \\
Stopped, hard cap (1234, 2718) & 100/750 & 325, 326 \\
Uniform dial (42); RA-v3 (42) & 100/470 & 393; 216 \\
Uniform dial (1234, 2718) & 100/750 & 394, 390 \\
Scale-matched dial (42) & 100/750 & 326 \\
Exact-sum (42) & 100/750 & 310 \\
GRPO (2718; 48k, C.5) & 100/750 & 750 \\
\midrule
\multicolumn{3}{l}{\emph{MATH L3--5}}\\
GRPO, RA-balance, stopped (42) & 100/470 & 468, 204, 312 \\
Stopped (1234, 2718) & 100/750 & 312, 312 \\
\midrule
\multicolumn{3}{l}{\emph{Llama (Appendix~H)}}\\
all three arms & 20/470 & 184--468 \\
\bottomrule
\end{tabular}
\caption{Learning-rate schedule (warmup steps / cosine horizon) and
optimizer steps actually run, per arm. The following comparisons are
schedule-matched: GRPO vs.\ fixed-EMA (C.6); stopped-sum vs.\ uniform
dial at each seed (D); and the MATH seed-42 arms. The following are
\emph{not} schedule-matched: stopped-sum vs.\ GRPO and vs.\ fixed-EMA on
GSM8K; and the seed-42 stopped-sum reference vs.\ the scale-matched dial
and vs.\ the exact-aggregation arm (both 750-step horizons).}
\label{tab:app-sched}
\end{table}

\subsection{A.3\ Arms (precise definitions)}
All arms share the configuration of Table~\ref{tab:app-config} and
differ only in the sampling rule and advantage construction:
\begin{itemize}\itemsep2pt
\item \textbf{GRPO}: exactly $G{=}8$ draws per
prompt; group-mean baseline; $1/\sigma$ normalization (reference TRL
loss, unchanged).
\item \textbf{GRPO w/o $\sigma$}:
ablates only the $1/\sigma$ normalization. The faithful Dr.GRPO
\citep{liu2025drgrpo} additionally replaces the per-sequence
$1/|o_i|$ length normalization with a constant normalizer; our trainer
now implements this (token-sum over the constant generation budget) for
the rerun arm.
\item \textbf{DAPO-DS}: dynamic-sampling refill
isolated from the DAPO bundle: fixed-$G$ groups, degenerate groups
replaced by resampling replacement prompts (up to 3 retries), group-mean
advantages.
\item \textbf{RA-balance}: our single-stack
reimplementation of Reinforce-Ada's core components: sequential
sampling until the group has $\ge G/2$ of each outcome or the budget
$B$ is exhausted; downsample to a balanced $G{=}8$; pool-mean baseline
\citep{reinforceada2025}. Not the official stack.
\item \textbf{RA-v3}: RA-balance plus the plug-in
$1/\hat p_{\mathrm{pool}}$ advantage reweighting of the revised recipe
(weight clipped at $2B$).
\item \textbf{Stopped-sum (ours)}: sample chunks
of $c$ until the group is reward-mixed or $B$ is reached; keep
\emph{every} rollout; predictable per-prompt EMA baseline
($\alpha{=}0.1$, frozen within the batch); unweighted stopped sum.
\item \textbf{Uniform dial}: identical
sampler; each prompt's stopped sum is additionally reweighted by the
predictable $1/w_{c,B}(\hat p_s)$ of the dial theorem, targeting the
uniform (mean-accuracy) objective.
\item \textbf{Scale-matched dial}: the uniform dial multiplied by
the constant $C{=}8.81$, fixed before training (D.2).
\item \textbf{Exact-sum}: stopped-sum with
trajectory token sums over the constant generation budget and no
per-group mean (trainer flag \texttt{--loss\_agg sum\_const}), the
aggregation under which Theorems~1--2 hold (G.8).
\item \textbf{Fixed-EMA (control, C.6)}: exactly $G{=}8$ draws per
prompt with no stopping and no retries, combined with stopped-sum's
predictable per-prompt EMA baseline, keep-all, no $1/\sigma$, and
stopped-sum's loss aggregation. Relative to stopped-sum it changes only
the sampler (and the schedule, Table~\ref{tab:app-sched}). Relative to
GRPO it changes the baseline and removes $1/\sigma$.
\end{itemize}
DAPO-DS, RA-balance and RA-v3 each isolate one mechanism (refill,
balanced downsampling, plug-in reweighting) inside our trainer. They
are controlled comparisons of those mechanisms, not reproductions of the
full DAPO or Reinforce-Ada systems, whose other components (e.g.\ DAPO's
clip-higher and overlong shaping, Reinforce-Ada's verl stack and
defaults) are not included.

\subsection{A.4\ The matched-budget protocol}
Because the number of rollouts generated per optimizer step changes with the policy, the total rollout budget cannot be controlled reliably by fixing the number of training steps. In the wave-1 stopped-sum run, for example, the average number of rollouts per prompt increased from $9.2$ to $13.6$ as the difficulty distribution became more polarized. We therefore impose a hard cap on the cumulative number of generated rollouts for all matched-budget arms. The trainer tracks the global rollout count before any downsampling, which provides a common and faithful measure of computational cost for both keep-all and downsampling methods, and terminates after the first optimizer step that reaches or exceeds the cap. The resulting rollout counts were $30{,}024$ for stopped-sum, $30{,}008$ for the uniform dial, and $30{,}032$ for RA-v3, compared with $30{,}080$ for the step-sized GRPO baseline and
$30{,}000$ for the fixed-EMA control at all three seeds.
Only the hard-cap arms (and GRPO, whose step count fixes its budget)
are budget-matched. The wave-1 DAPO-DS and RA-balance runs were sized by
step count and generated $31.8$k and $33.6$k rollouts ($+6\%$ and $+12\%$),
and the wave-1 stopped-sum run without a hard cap generated $40.3$k
($+34\%$).

\subsection{A.5\ Evaluation protocol}
\paragraph{Validation and test evaluation.} 500 validation / 500 test
prompts, decoded greedily and by sampling at the training configuration;
answer accuracy under the training reward.

\paragraph{Benchmark evaluation.} Ave@32 and the unbiased pass@$k$
estimator \citep{chen2021codex} for $k \le 32$ (note Ave@32 $\equiv$
pass@1): 32 samples per problem at temperature $1.0$, top-$p$ $1.0$,
\emph{top-$k$ disabled}, generation cap 2048, prompt cap 2048, both
end-of-text and end-of-turn stop tokens, fixed seed. Benchmarks:
MATH500 ($n{=}500$), AMC23 ($40$), Minerva Math ($272$), OlympiadBench
text-only single-answer ($581$), AIME24 ($30$); math-verify scoring.
Uncertainty: paired problem-level bootstrap, $2\times10^4$ resamples;
comparisons are made only between arms with identical completed problem
sets. We mirror the \emph{evaluation} protocol of
\citet{reinforceada2025}; their training data differs (an OpenR1-Math
subset), so no cross-paper number comparison is made anywhere.

\subsection{A.6\ Compute accounting}
Chunk size $c$ is a parameter of the implied objective, not only of
cost. Stopping can occur only at chunk boundaries, so the capped weight
$w_{c,B}$ of Eq.~(5) of the main paper, and its antiderivative
$W_{c,B}$, depend on $c$: at $B{=}24$, $c{=}8$ gives
$w = 8\,[1 + p^8 + a^8 + p^{16} + a^{16}] \in [8, 24]$ ($a = 1-p$),
while $c{=}1$ gives $1 + \sum_{m=1}^{23}(p^m + a^m)$, which tends to
$1/q - 1$ as $B \to \infty$. Changing $c$ also changes variance and wall-clock
($+50\%$ step time at $c{=}4$ vs.\ $c{=}8$). Every arm in this paper
uses $c{=}8$.
\begin{table}[h]
\centering\small
\setlength{\tabcolsep}{4pt}
\begin{tabular}{lrrrrrr}
\toprule
Arm & steps & paid & trained & disc. & s/step & GPU-h \\
\midrule
GRPO              & 470 & 30.1k & 30.1k & 0\%  & 218 & 77.8 \\
GRPO w/o $\sigma$ & 470 & 30.1k & 30.1k & 0\%  & 222 & 78.4 \\
DAPO-DS           & 380 & 31.8k & 24.3k & 23\% & 267 & 77.1 \\
RA-balance        & 235 & 33.6k & 15.0k & 55\% & 439 & 78.2 \\
Stopped-sum       & 420 & 40.3k & 40.3k & 0\%  & 250 & 78.8 \\
\bottomrule
\end{tabular}
\caption{Wave-1 compute accounting. ``paid'' = generated rollouts;
``trained'' = rollouts contributing gradient. All arms consumed
essentially equal wall-clock ($77$--$79$ GPU-h on $2\times$A100
including evaluations); they convert it into training signal very
differently. RA-balance discards $55\%$ of what it generates at
$2\times$ the step time.}
\label{tab:app-compute}
\end{table}

\section{B.\ Validation and Test Results in Full}

\begin{table*}[t]
\centering\small
\begin{tabular}{lrrcccc}
\toprule
Arm & steps & rollouts & val greedy & val sampled & test greedy & test sampled \\
\midrule
Base (pre-RL) & --- & --- & 0.158 & 0.354 & 0.118 & 0.362 \\
GRPO & 470 & 30.1k & 0.860 & 0.794 & 0.726 & 0.672 \\
GRPO w/o $\sigma$ & 470 & 30.1k & 0.852 & 0.752 & 0.708 & 0.684 \\
DAPO-DS & 380 & 31.8k & 0.864 & 0.768 & 0.716 & 0.690 \\
RA-balance & 235 & 33.6k & 0.862 & 0.692 & 0.724 & 0.642 \\
Stopped-sum (ours, no hard cap) & 420 & 40.3k & 0.826 & 0.810 & 0.720 & 0.708 \\
Stopped-sum (ours, hard 30k cap) & 332 & 30.0k & 0.840 & 0.830 & 0.712 & 0.726 \\
\quad exact-sum aggregation (30k cap) & 310 & 30.0k & 0.834 & 0.810 & 0.712 & 0.720 \\
\quad + uniform dial (30k cap) & 393 & 30.0k & 0.816 & 0.740 & 0.666 & 0.608 \\
\quad + scale-matched dial (30k cap) & 326 & 30.0k & 0.814 & 0.830 & 0.740 & 0.712 \\
Fixed-EMA control (30k cap) & 468 & 30.0k & 0.836 & 0.814 & 0.706 & 0.706 \\
RA-v3 (reimpl., hard 30k cap) & 216 & 30.0k & 0.852 & 0.736 & 0.710 & 0.688 \\
\midrule
\multicolumn{7}{l}{\emph{Second seed (1234):}} \\
GRPO & 470 & 30.1k & 0.858 & 0.748 & 0.748 & 0.712 \\
RA-balance & 235 & 33.1k & 0.868 & 0.718 & 0.734 & 0.628 \\
Stopped-sum (ours, no hard cap) & 420 & 41.0k & 0.854 & 0.798 & 0.742 & 0.720 \\
\midrule
\multicolumn{7}{l}{\emph{Theory-driven arms (seed 42, hard 30k cap):}} \\
Stopped-sum $B{=}16$ & 364 & 29.9k & 0.828 & 0.818 & 0.738 & 0.722 \\
Stopped-sum $B{=}32$ & 300 & 30.0k & 0.824 & 0.790 & 0.722 & 0.730 \\
First-success ($\log p$) & 447 & 30.0k & 0.838 & 0.838 & 0.718 & 0.710 \\
Dr.GRPO (faithful) & 468 & 30.0k & 0.852 & 0.804 & 0.740 & 0.696 \\
\midrule
\multicolumn{7}{l}{\emph{MATH L3--5 setting (seed 42, hard 30k cap):}} \\
Base (pre-RL) & --- & --- & 0.438 & 0.420 & 0.344 & 0.346 \\
GRPO & 468 & 30.0k & 0.644 & 0.560 & 0.522 & 0.490 \\
RA-balance & 204 & 30.0k & 0.624 & 0.546 & 0.530 & 0.440 \\
Stopped-sum (ours) & 312 & 30.0k & 0.596 & 0.560 & 0.532 & 0.482 \\
\bottomrule
\end{tabular}
\caption{Complete validation and test results (answer accuracy on GSM8K, with MATH L3--5 in the last block).
The hard-30k-cap rows are strictly rollout-matched via the
generated-rollout cap of A.4; the other rows are not (A.4). The second seed replicates the full
ordering: stopped-sum best sampled on both splits, RA-balance worst,
GRPO between. Exact-sum aggregation is the form to which Theorems~1--2
apply (G.8). The fixed-EMA control is reported at three seeds in C.6.
Schedules differ across rows (Table~\ref{tab:app-sched}).}
\label{tab:app-wave1}
\end{table*}

Observations:
(i) greedy accuracy clusters tightly across GRPO / DAPO-DS / RA-balance,
with DAPO-DS $\approx$ GRPO, as the refill-neutrality
proposition predicts (refill preserves relative prompt weights; a
global factor $1/\bar m(\theta) \approx 1.30$ remains, see G.7);
(ii) most of the headline ``gain'' over the base model is greedy-decoding
repair (base collapses to $0.158$ val-greedy vs $0.354$ val-sampled);
sampled-mode deltas are the honest capability measure;
(iii) on the sampled metric stopped-sum leads on both splits, and the
strictly rollout-matched replication preserves the lead
($+3.6$/$+5.4$ pp sampled over GRPO at equal generated budget with a
small greedy trade);
(iv) the rollout-matched run also \emph{outperforms} the 40.3k wave-1
stopped-sum on test: the budget overshoot bought nothing
(single-seed observation);
(v) RA-balance shows the opposite trade: competitive greedy, worst
sampled accuracy of all arms, consistent with its biased implied
weighting and $55\%$ discard rate;
(vi) RA-v3, the revised recipe's plug-in $1/\hat p_{\mathrm{pool}}$
reweighting run at a strictly matched 30k \emph{generated} budget
(it trains on only 13.9k after downsampling, a $54\%$ discard),
partially repairs the sampled deficit ($+4.4$/$+4.6$ pp over RA-balance,
with less compute) but remains below GRPO on validation-sampled
($-5.8$ pp) and decisively below the budget-matched stopped-sum
($-9.4$/$-3.8$ pp sampled): targeting the log-family objective through
noisy plug-in weights and discarded rollouts recovers only part of what
the sampler-realized estimator gets exactly.
(vii) The fixed-EMA control (C.6) qualifies (iii): with the same
predictable keep-all baseline but no stopping, it matches stopped-sum
on the validation and test splits (3-seed means $.809$ vs.\ $.811$ val-sampled,
$.701$ vs.\ $.712$ test-sampled). The validation/test gain over GRPO is
therefore a property of the predictable keep-all baseline rather than
of stopping. Stopping adds a separate, smaller increment on the
benchmarks (C.6).
(viii) Sensitivity to the stopping rule: at the matched 30k budget,
caps $B{=}16/24/32$ reach test-sampled $.722/.726/.730$, all above
GRPO's $.672$, with validation-sampled $.818/.830/.790$ against GRPO's
$.794$. First-success stopping (a $\log p$ objective) reaches
$.838/.710$. The gains therefore do not depend on a single rule, and the
best rule depends on the metric. We do not claim the log-odds objective
is optimal; these runs differ in warmup from the $B{=}24$ arm
(Table~\ref{tab:app-sched}).

\section{C.\ Benchmark Evaluation in Full}

\begin{table*}[t]
\centering\small
\setlength{\tabcolsep}{4.5pt}
\begin{tabular}{lccccc}
\toprule
Arm & MATH500 & AMC23 & Minerva & OlympiadB. & AIME24 \\
 & ($n{=}500$) & ($40$) & ($272$) & ($581$) & ($30$) \\
\midrule
Base (pre-RL) & .276\,/\,.884 & .162\,/\,.875 & .081\,/\,.449 & .122\,/\,.601 & .022\,/\,.267 \\
GRPO & .382\,/\,.916 & .227\,/\,.775 & .111\,/\,.493 & .164\,/\,.599 & .026\,/\,.367 \\
GRPO w/o $\sigma$ & .376\,/\,.914 & .224\,/\,.825 & .114\,/\,.471 & .161\,/\,.613 & .030\,/\,.267 \\
DAPO-DS & .379\,/\,.918 & .209\,/\,.875 & .108\,/\,.474 & .162\,/\,.594 & .033\,/\,.333 \\
RA-balance & .345\,/\,.902 & .190\,/\,.800 & .096\,/\,.460 & .146\,/\,.589 & .028\,/\,.267 \\
Stopped-sum (ours, no hard cap) & .439\,/\,.912 & .255\,/\,.850 & .136\,/\,.511 & .188\,/\,.647 & .027\,/\,.333 \\
Stopped-sum (hard 30k cap) & .463\,/\,.914 & .275\,/\,.875 & .150\,/\,.478 & .202\,/\,.635 & .033\,/\,.200 \\
\quad + uniform dial (30k cap) & .390\,/\,.908 & .224\,/\,.875 & .120\,/\,.471 & .166\,/\,.618 & .024\,/\,.267 \\
RA-v3 (reimpl., 30k cap) & .364\,/\,.912 & .192\,/\,.825 & .101\,/\,.471 & .154\,/\,.599 & .035\,/\,.267 \\
\bottomrule
\end{tabular}
\caption{Competition benchmarks: pass@1\,/\,pass@32 from 32 samples per
problem (Ave@32 $\equiv$ pass@1). Wave-1 (seed-42) policies; the matrix
is complete. Note DAPO-DS tracks GRPO on OlympiadBench
($.162$ vs $.164$), as refill neutrality (of relative prompt
weights) predicts. Seed-paired results for the hard-cap arm at seeds
1234/2718 and for the fixed-EMA control are in C.6.}
\label{tab:app-bench}
\end{table*}

\begin{table}[h]
\centering\small
\setlength{\tabcolsep}{3.5pt}
\begin{tabular}{lcc}
\toprule
benchmark & $\Delta$pass@1 [95\% CI] & $\Delta$pass@32 [95\% CI] \\
\midrule
\multicolumn{3}{l}{\emph{Stopped-sum vs.\ GRPO:}}\\
MATH500  & $+.057\;[+.048, +.067]$ & $-.004\;[-.024, +.016]$ \\
OlympiadB. & $+.023\;[+.017, +.030]$ & $+.048\;[+.019, +.078]$ \\
Minerva  & $+.025\;[+.016, +.034]$ & $+.019\;[-.022, +.059]$ \\
AMC23    & $+.028\;[+.002, +.056]$ & $+.075\;[.000, +.175]$ \\
AIME24   & $+.001\;[-.010, +.014]$ & $-.034\;[-.167, +.100]$ \\
\midrule
\multicolumn{3}{l}{\emph{Stopped-sum vs.\ RA-balance:}}\\
MATH500  & $+.095\;[+.085, +.105]$ & $+.010\;[-.010, +.030]$ \\
OlympiadB. & $+.042\;[+.035, +.049]$ & $+.059\;[+.029, +.088]$ \\
Minerva  & $+.040\;[+.030, +.051]$ & $+.052\;[+.015, +.088]$ \\
AMC23    & $+.065\;[+.033, +.098]$ & $+.050\;[-.075, +.175]$ \\
\midrule
\multicolumn{3}{l}{\emph{RA-balance vs.\ GRPO:}}\\
MATH500  & $-.037\;[-.047, -.028]$ & $-.014\;[-.034, +.006]$ \\
OlympiadB. & $-.019\;[-.024, -.013]$ & $-.010\;[-.034, +.016]$ \\
Minerva  & $-.015\;[-.025, -.006]$ & $-.033\;[-.070, +.004]$ \\
AMC23    & $-.037\;[-.067, -.008]$ & $+.025\;[-.075, +.125]$ \\
\bottomrule
\end{tabular}
\caption{Paired problem-level bootstrap contrasts ($2\times10^4$
resamples), conditional on the trained checkpoints. Stopped-sum
(no-hard-cap arm) improves pass@1 over GRPO on every powered benchmark
with pass@32 statistically unchanged, except significantly better on
OlympiadBench (the hardest set, where the tail has headroom); the
hard-30k capped arm's significant AIME24 pass@32 deficit is reported
with the MATH-trained contrasts below. It
dominates the downsampling competitor, which itself lands significantly
below plain GRPO at pass@1 on all four powered benchmarks.}
\label{tab:app-boot}
\end{table}

\paragraph{Honesty note (pass@$k$ slope).} We hypothesized a priori that greater emphasis on difficult prompts would produce gains in pass@$k$ that increase with $k$. The results support this prediction only on benchmarks with sufficient headroom. On MATH500, where performance is already near ceiling (pass@32 $\approx .91$), the difference between methods decreases significantly with $k$, with most of the improvement concentrated at pass@1. On OlympiadBench, by contrast, improvements are observed at both pass@1 and pass@32. We therefore report these two endpoints separately rather than summarize performance by the slope across $k$. Indeed, this slope correlates strongly and negatively with an arm's own pass@1 ($r=-0.94$), indicating that it confounds response diversity with the overall degree of training.

\subsection{C.2\ Second-seed replication (seed 1234): full suites}
This suite predates the hard generated-rollout cap: its stopped-sum run
generated 41.0k rollouts (vs.\ GRPO's 30.1k). It therefore supports the
\emph{ordering} of the arms, not the matched-budget margin; the
matched-30k seed replication is Appendix~C.5. (GRPO's own generated
budget is step-deterministic, $470 \times 64 = 30.1$k at any seed, so
the seed-1234 GRPO run here is already budget-matched.)
\begin{table*}[t]
\centering\small
\setlength{\tabcolsep}{4.5pt}
\begin{tabular}{lccccc}
\toprule
Arm & MATH500 & AMC23 & Minerva & OlympiadB. & AIME24 \\
\midrule
GRPO & .381\,/\,.916 & .203\,/\,.850 & .109\,/\,.485 & .167\,/\,.608 & .030\,/\,.267 \\
RA-balance & .355\,/\,.914 & .184\,/\,.825 & .100\,/\,.471 & .152\,/\,.602 & .036\,/\,.367 \\
Stopped-sum (no hard cap) & .433\,/\,.912 & .246\,/\,.825 & .136\,/\,.504 & .184\,/\,.633 & .033\,/\,.367 \\
\bottomrule
\end{tabular}
\caption{Seed-1234 policies, pass@1\,/\,pass@32. The pass@1 ordering
(stopped $>$ GRPO $>$ RA) replicates on every powered benchmark, with
deltas within $1.5$ pp of seed 42; all four powered pass@1 contrasts are
CI-significant (Table~\ref{tab:app-newci}).}
\label{tab:app-s1234}
\end{table*}

\subsection{C.3\ Benchmarks with MATH-trained policies}
Table~\ref{tab:app-mathbench} reports the full five-benchmark suites
for the MATH-L3--5-trained policies. The pass@1 ordering reproduces
the GSM8K ordering on every powered benchmark despite the
validation/test parity discussed in the main text.

\begin{table*}[h]
\centering\small
\setlength{\tabcolsep}{4.5pt}
\begin{tabular}{lccccc}
\toprule
Arm & MATH500 & AMC23 & Minerva & OlympiadB. & AIME24 \\
\midrule
GRPO & .373\,/\,.892 & .215\,/\,.850 & .104\,/\,.485 & .158\,/\,.604 & .029\,/\,.233 \\
RA-balance & .339\,/\,.900 & .183\,/\,.800 & .097\,/\,.460 & .146\,/\,.604 & .029\,/\,.300 \\
Stopped-sum & .434\,/\,.908 & .250\,/\,.800 & .137\,/\,.496 & .186\,/\,.644 & .024\,/\,.300 \\
\bottomrule
\end{tabular}
\caption{MATH-L3--5-trained policies, pass@1\,/\,pass@32. The pass@1
ordering reproduces on all four powered benchmarks despite the
validation/test parity (main text): stopped-sum over GRPO is
CI-significant on each, and its OlympiadBench pass@32 gain
($+.040$, CI $[+.012,+.067]$) is significant as well.}
\label{tab:app-mathbench}
\end{table*}

\subsection{C.4\ Bootstrap contrasts for the post-wave-1 arms}
Table~\ref{tab:app-newci} gives the paired problem-bootstrap
contrasts for the arms trained after wave 1, each against the matched
GRPO anchor on the two benchmarks powered for pass@1 differences; the
full nine-contrast set ships with the code.

\begin{table}[h]
\centering\footnotesize
\setlength{\tabcolsep}{2pt}
\begin{tabular}{lcc}
\toprule
 & $\Delta$p@1 [95\% CI] & $\Delta$p@32 [95\% CI] \\
\midrule
\multicolumn{3}{l}{\emph{Capped stopped-sum vs.\ GRPO:}}\\
MATH500 & $+.081\,[+.071,+.091]$ & $-.002\,[-.024,+.020]$ \\
OlympiadB. & $+.038\,[+.030,+.046]$ & $+.036\,[+.007,+.065]$ \\
\multicolumn{3}{l}{\emph{Uniform dial vs.\ GRPO:}}\\
MATH500 & $+.007\,[-.002,+.017]$ & $-.008\,[-.028,+.012]$ \\
OlympiadB. & $+.002\,[-.004,+.008]$ & $+.019\,[-.009,+.046]$ \\
\multicolumn{3}{l}{\emph{MATH-trained stopped-sum vs.\ GRPO:}}\\
MATH500 & $+.061\,[+.052,+.070]$ & $+.016\,[-.004,+.036]$ \\
OlympiadB. & $+.028\,[+.021,+.034]$ & $+.040\,[+.012,+.067]$ \\
\bottomrule
\end{tabular}
\caption{Paired problem bootstrap ($2{\times}10^4$), post-wave-1
contrasts; full nine-contrast table in the released results
(\texttt{results/new\_contrast\_bootstrap.json}). Disclosure: the capped
arm's AIME24 pass@32 is significantly \emph{below} GRPO
($-.167$, CI $[-.300,-.033]$, $n{=}30$), the one negative cell among
the powered-and-unpowered set, reported in the main text.
At seed 1234 the same contrast is $.000$ $[-.133,+.133]$ (C.6, C.8),
so we read the seed-42 cell as a seed-level fluctuation on a 30-problem
set, not as a systematic coverage loss.}
\label{tab:app-newci}
\end{table}

\subsection{C.5\ Matched-budget training-seed replication}
All runs in this subsection use the identical hard-30k generated-rollout
protocol of the main paper (Appendix~A.4), varying \emph{only} the
training seed: the uniform dial at seeds $42/1234/2718$, capped
stopped-sum (GSM8K) at seeds $42/1234/2718$, capped stopped-sum (MATH
L3--5) at seeds $42/1234/2718$, and the scale-matched dial
($C/w_{8,24}(\hat p)$, $C{=}8.81$) at seed $42$. GRPO's generated
budget is step-deterministic ($30.1$k at every seed), so the seed-1234
GRPO run of Appendix~C.2 already provides a budget-matched GRPO
replicate, and a fresh seed-2718 GRPO run completes the GRPO triple. The seed reruns skip the pre-training base
evaluation; the base model is frozen, and each seed's split-level base
values are already measured (MATH: the seed-42 run and the first
seed-1234 attempt; GSM8K: the dial run of the same seed, which shares
the split). Training and post-training evaluation are otherwise
identical. Per-seed validation and test
results are tabulated as runs complete; bootstrap intervals remain
checkpoint-conditional, and cross-seed consistency is reported as sign
agreement, mean, and minimum across seeds.

\begin{center}\footnotesize\setlength{\tabcolsep}{3pt}
\begin{tabular}{lcccc}
\toprule
arm (all hard 30k) & val-g & val-s & test-g & test-s \\
\midrule
Stopped-sum, seed 42 (reference) & .840 & .830 & .712 & .726 \\
Stopped-sum, seed 1234 & .854 & .804 & .748 & .744 \\
Stopped-sum, seed 2718 & .828 & .798 & .732 & .666 \\
GRPO, seed 42 (reference) & .860 & .794 & .726 & .672 \\
GRPO, seed 1234 (Appendix~C.2) & .858 & .748 & .748 & .712 \\
GRPO, seed 2718 (48k) & .828 & .774 & .714 & .700 \\
Uniform dial, seed 42 & .816 & .740 & .666 & .608 \\
Uniform dial, seed 1234 & .814 & .716 & .690 & .658 \\
Uniform dial, seed 2718 & .804 & .728 & .674 & .578 \\
Exact-sum, seed 42 & .834 & .810 & .712 & .720 \\
Scale-matched dial $C{=}8.81$, seed 42 & .814 & .830 & .740 & .712 \\
\midrule
\multicolumn{5}{l}{\emph{MATH L3--5 setting:}} \\
Stopped-sum, seed 42 (reference) & .596 & .560 & .532 & .482 \\
Stopped-sum, seed 1234 & .634 & .558 & .532 & .512 \\
Stopped-sum, seed 2718 & .608 & .570 & .562 & .554 \\
\bottomrule
\end{tabular}
\end{center}

Against the fixed seed-42 stopped reference (the comparison quoted in
the main text), the dial deficit is val-sampled 9.0/11.4/10.2 pp
(mean 10.2) and test-sampled 11.8/6.8/14.8 pp (mean 11.1), never
smaller than 6.8 pp. With all three stopped seeds complete, the
sharper \emph{seed-paired} contrast --- each dial run against the
stopped run of its own seed, which shares its data split --- gives
val-sampled $+9.0/+8.8/+7.0$ pp (mean $+8.3$, sd $1.1$) and
test-sampled $+11.8/+8.6/+8.8$ pp (mean $+9.7$, sd $1.8$): positive at
every seed on both splits, never below $7.0$ pp, and the dial lands
below the same-seed GRPO run at all three seeds on both splits. The
scale-matched dial row is analyzed in Section~D.2, which traces the
deficit to the global-scale channel.

\paragraph{Budget note (GRPO arms).}
The GRPO arms are fixed-$G{=}8$ with no stopping, so budget matching
is by step count: the seed-42 and seed-1234 runs use the 470-step wave
configuration ($30{,}080$ generated rollouts, matching the hard-30k
arms). The seed-2718 GRPO run was launched with the default 750-step
schedule and generated $48{,}000$ rollouts --- $1.6\times$ the matched
budget --- so its final-checkpoint row (marked 48k above) is
\emph{not} budget-matched; of its checkpoints only steps 500 and 750
survive rotation, and the 500-step checkpoint ($32{,}000$ rollouts,
within $7\%$ of budget) is the closest matched point.

The seed-paired stopped-over-GRPO margin on the two budget-matched
pairs is positive on both splits: val-sampled $+3.6/+5.6$ pp and
test-sampled $+5.4/+3.2$ pp at seeds $42/1234$, and every stopped-sum
val-sampled value exceeds every GRPO val-sampled value across all
seeds and budgets ($\min$ .798 vs.\ $\max$ .794). Against the
over-budget 48k seed-2718 GRPO, the seed-2718 stopped run reads
$+2.4$ pp val-sampled and $-3.4$ pp test-sampled; we report this pair
for completeness but do not treat it as a matched replicate in either
direction. On MATH L3--5
the validation/test parity finding replicates at seeds 1234 and 2718:
val-sampled .558 and .570 against .560 at seed 42, with test-sampled
.512 and .554 above both the seed-42 stopped run and GRPO. All GSM8K
and MATH arms are complete.

\paragraph{Schedule note.} The stopped-sum and GRPO rows in this subsection
are budget-matched but not schedule-matched. The stopped-sum runs use
warmup 100 with a cosine horizon of 470 steps (seed 42) or 750 steps
(seeds 1234/2718) and reach the cap after 325--332 steps. The
budget-matched GRPO runs use warmup 20 over 470 steps and reach the cap
after 470 steps (Table~\ref{tab:app-sched}). At the cap, the stopped-sum
learning rate is still about $0.31\times$ (seed 42) or $0.73\times$
(seeds 1234/2718) of its peak, while GRPO's has decayed to about zero.
The stopped-minus-GRPO margins in this subsection may therefore include
a schedule effect. The seed-paired uniform-dial contrasts are
schedule-matched at every seed.

\begingroup
\subsection{C.6\ Separating the predictable baseline from stopping: the
fixed-EMA control}
Stopped-sum differs from GRPO in two ways: it stops adaptively, and it
uses a predictable keep-all baseline under which unanimous groups carry
nonzero advantages (under GRPO they contribute nothing). To separate
the two, the \emph{fixed-EMA} control (A.3) keeps exactly $G{=}8$ draws
per prompt with no stopping. It uses stopped-sum's predictable EMA
baseline (read before the group is sampled, updated after), keeps every
rollout, applies no $1/\sigma$, and uses the same aggregation, data
splits, and hard 30k generated-rollout cap ($30{,}000$ at every seed).
It was run at seeds 42/1234/2718, each on the split of the
corresponding stopped-sum and GRPO seed. Fixed-EMA $\to$ stopped-sum
changes the sampler and the schedule. GRPO $\to$ fixed-EMA changes the
baseline and removes $1/\sigma$; it is schedule-matched
(Table~\ref{tab:app-sched}).

\paragraph{The mechanism is exercised.} Over steps $\ge 50$,
$34$--$36\%$ of fixed-EMA's groups are unanimous. Of these, $78$--$80\%$
carry nonzero advantages (the rest meet an EMA saturated at exactly 0
or 1), and they account for $25$--$26\%$ of the total absolute advantage
mass. Gradient norms (mean $.023$--$.028$ before clipping, clip fraction
$0$) are two-thirds to four-fifths of stopped-sum's $.035$, consistent
with a fixed weight $8$ versus $w_{8,24}(p) \in [8,24]$. Mean token KL is
$.0030$--$.0031$ against stopped-sum's $.0019$. Replaying the trace, the
advantage equals $r - b$ and $b$ equals the predictable EMA on every row.

\begin{table}[h]
\centering\footnotesize
\setlength{\tabcolsep}{3pt}
\begin{tabular}{lcccc}
\toprule
arm, seed & val-g & val-s & test-g & test-s \\
\midrule
GRPO, 42 / 1234 & .860/.858 & .794/.748 & .726/.748 & .672/.712 \\
Fixed-EMA, 42 & .836 & .814 & .706 & .706 \\
Fixed-EMA, 1234 & .860 & .804 & .734 & .704 \\
Fixed-EMA, 2718 & .834 & .808 & .708 & .694 \\
Fixed-EMA, mean & .843 & .809 & .716 & .701 \\
Stopped-sum, mean & .841 & .811 & .731 & .712 \\
\bottomrule
\end{tabular}
\caption{GSM8K validation and test splits, hard 30k cap. Stopped-sum
per-seed values are in C.5. Seed-paired stopped-minus-fixed-EMA
differences are $+1.6/0.0/-1.0$ pp val-sampled and $+2.0/+4.0/-2.8$ pp
test-sampled at seeds 42/1234/2718: tied within seed noise.}
\label{tab:app-fixedema-dev}
\end{table}

\paragraph{Validation and test splits.} The two predictable-baseline arms tie
(Table~\ref{tab:app-fixedema-dev}). Fixed-EMA already shows most of the
sampled-accuracy gain over GRPO that stopped-sum shows
(val-sampled $+2.0/+5.6$ pp at seeds 42/1234). On the validation and test
splits, the sampled gain is a property of the predictable keep-all
baseline, not of stopping.

\begin{table*}[t]
\centering\small
\setlength{\tabcolsep}{4pt}
\begin{tabular}{llccccc}
\toprule
arm & seed & MATH500 & OlympiadB. & Minerva & AMC23 & AIME24 \\
\midrule
GRPO & 42 & .382\,/\,.916 & .164\,/\,.599 & .111\,/\,.493 & .227\,/\,.775 & .026\,/\,.367 \\
GRPO & 1234 & .381\,/\,.916 & .166\,/\,.608 & .109\,/\,.485 & .203\,/\,.850 & .030\,/\,.267 \\
Fixed-EMA & 42 & .438\,/\,.920 & .188\,/\,.642 & .145\,/\,.493 & .253\,/\,.800 & .039\,/\,.300 \\
Fixed-EMA & 1234 & .438\,/\,.922 & .189\,/\,.644 & .140\,/\,.463 & .241\,/\,.925 & .032\,/\,.233 \\
Fixed-EMA & 2718 & .434\,/\,.916 & .187\,/\,.632 & .137\,/\,.489 & .259\,/\,.900 & .034\,/\,.233 \\
Stopped-sum (30k) & 42 & .463\,/\,.914 & .202\,/\,.635 & .150\,/\,.478 & .275\,/\,.875 & .033\,/\,.200 \\
Stopped-sum (30k) & 1234 & .474\,/\,.920 & .206\,/\,.642 & .161\,/\,.504 & .261\,/\,.825 & .030\,/\,.267 \\
Stopped-sum (30k) & 2718 & .472\,/\,.918 & .203\,/\,.630 & .161\,/\,.496 & .254\,/\,.850 & .043\,/\,.300 \\
\midrule
GRPO & mean & .382\,/\,.916 & .165\,/\,.603 & .110\,/\,.489 & .215\,/\,.812 & .028\,/\,.317 \\
Fixed-EMA & mean & .437\,/\,.919 & .188\,/\,.639 & .141\,/\,.482 & .251\,/\,.875 & .035\,/\,.256 \\
Stopped-sum (30k) & mean & .470\,/\,.917 & .204\,/\,.636 & .157\,/\,.493 & .263\,/\,.850 & .035\,/\,.256 \\
\bottomrule
\end{tabular}
\caption{Seed-paired benchmarks, pass@1\,/\,pass@32 (protocol of
A.5). The seed-1234/2718 hard-cap stopped-sum checkpoints of C.5 were
evaluated under the identical protocol. The seed-2718 GRPO run is the
48k-rollout run of C.5 and is excluded because it is not budget-matched.
The seed-42 stopped-sum checkpoint (the one in
Table~\ref{tab:bench}) is the lowest of the three on MATH500, so the
single-seed comparison understates the stopping increment.}
\label{tab:app-fixedema-bench}
\end{table*}

\begin{table}[h]
\centering\footnotesize
\setlength{\tabcolsep}{2pt}
\begin{tabular}{lcc}
\toprule
 & $\Delta$p@1 [95\% CI] & $\Delta$p@32 [95\% CI] \\
\midrule
\multicolumn{3}{l}{\emph{Stopped-sum $-$ fixed-EMA, pooled over 3 seeds:}}\\
MATH500 & $+.033\,[+.027,+.039]$ & $-.002\,[-.016,+.011]$ \\
OlympiadB. & $+.016\,[+.011,+.021]$ & $-.003\,[-.022,+.015]$ \\
Minerva & $+.017\,[+.010,+.024]$ & $+.011\,[-.015,+.037]$ \\
AMC23 & $+.013\,[-.007,+.033]$ & $-.025\,[-.058,+.008]$ \\
AIME24 & $+.000\,[-.013,+.012]$ & $+.000\,[-.078,+.078]$ \\
\multicolumn{3}{l}{\emph{Fixed-EMA $-$ GRPO, seed 42 / seed 1234 ($\Delta$p@1):}}\\
MATH500 & \multicolumn{2}{l}{$+.056\,[+.046,+.066]$ / $+.057\,[+.047,+.067]$} \\
OlympiadB. & \multicolumn{2}{l}{$+.024\,[+.017,+.031]$ / $+.022\,[+.016,+.029]$} \\
Minerva & \multicolumn{2}{l}{$+.034\,[+.024,+.044]$ / $+.031\,[+.020,+.042]$} \\
\bottomrule
\end{tabular}
\caption{Seed-paired problem bootstrap ($2{\times}10^4$
resamples; pooled = per problem, pass@$k$ averaged over each arm's
seeds, then differenced). Per seed, stopped-sum $-$ fixed-EMA on
MATH500 is $+.025/+.036/+.037$ (each CI excludes 0) and on OlympiadBench
$+.014/+.017/+.017$ (each CI excludes 0).}
\label{tab:app-fixedema-boot}
\end{table}

\paragraph{Benchmarks.} On the benchmarks the gain over GRPO splits
into two parts of unequal size (Tables~\ref{tab:app-fixedema-bench}
and~\ref{tab:app-fixedema-boot}). On MATH500, stopped-sum's pass@1 gain
of $+8.1/+9.3$ pp over GRPO at the two matched seeds consists of
$+5.6/+5.7$ pp from the predictable keep-all baseline (fixed-EMA $-$ GRPO)
and $+2.5/+3.6$ pp from stopping ($+3.7$ pp at seed 2718; $+3.3$ pp
pooled). Each part is CI-significant at every seed. OlympiadBench shows
the same split: $+2.4/+2.2$ pp from the baseline and $+1.4/+1.7/+1.7$ pp
from stopping. Minerva shows the same ordering, with the stopping part
significant at two of three seeds and pooled. AMC23 and AIME24 do not
separate the arms. Pass@32 does not differ between stopped-sum and
fixed-EMA on any benchmark (every pooled CI contains 0). Against GRPO,
both predictable-baseline arms have higher pass@32 on OlympiadBench and
are within noise elsewhere.

\paragraph{Reading.} The improvements over GRPO are therefore credited
to two mechanisms jointly. The predictable keep-all baseline accounts
for the validation/test gain and for most of the benchmark pass@1
gain. Stopping adds a smaller, seed-consistent benchmark pass@1
increment at equal generated budget, with pass@32 unchanged. The
stopping increment is \emph{not schedule-matched}: fixed-EMA uses
warmup 20 over 470 steps, and stopped-sum uses warmup 100 over 470 or
750 steps (Table~\ref{tab:app-sched}). Part of the $+2.5$ to $+3.7$ pp
may be a schedule effect; the seed with the shortest horizon (42) shows
the smallest increment. The GRPO-vs-fixed-EMA step is schedule-matched.
The compute-allocation results ($\E[N_s] = w_{c,B}(p_s)$, the hard-band
rollout share) and refill neutrality are properties of the sampler and
are unaffected.

\subsection{C.7\ Validation/test parity versus benchmark gains: decoding
diagnostics}
The validation and test splits are scored greedily and at the training
decoder (temperature $0.8$, top-$p$ $0.9$, top-$k$ $50$, 1024-token
cap). The benchmarks are scored with 32 samples at temperature $1.0$,
top-$p$ $1.0$, no top-$k$, and a 2048-token cap. Three observations
bear on the MATH L3--5 validation/test parity alongside the benchmark
pass@1 gain.

\paragraph{Greedy accuracy moves in both directions.} On MATH L3--5,
stopped-sum's validation-greedy accuracy is below GRPO's at every seed
($.596/.634/.608$ vs.\ $.644$), while its test-greedy accuracy is above
GRPO's at every seed ($.532/.532/.562$ vs.\ $.522$). On GSM8K,
validation greedy is lower at two of three seeds
($.840/.854/.828$ vs.\ $.860/.858/.828$), and test greedy is mixed
($.712/.748/.732$ vs.\ $.726/.748/.714$). We therefore do not
characterize greedy accuracy as ``lower at every seed.'' The MATH seed-42
GRPO and stopped-sum runs share the same schedule
(Table~\ref{tab:app-sched}).

\paragraph{Validation/test versus benchmark asymmetry is not specific to MATH.}
On GSM8K, fixed-EMA and stopped-sum tie on the validation and test splits under
the training decoder but separate on the benchmarks (C.6). The asymmetry
is thus a property of the two evaluation regimes (in-distribution
prompts under the training decoder vs.\ out-of-distribution prompts at
temperature 1.0 with a longer cap), not of the MATH training
distribution.

\begin{table}[h]
\centering\footnotesize
\setlength{\tabcolsep}{1.5pt}
\begin{tabular}{llccc}
\toprule
bench. & arm (seeds) & answered & acc.\,$\mid$\,ans. & pass@1 \\
\midrule
MATH500 & base & .844 & .327 & .276 \\
 & GRPO (42/1234) & .899/.904 & .425/.422 & .382/.381 \\
 & fixed-EMA (3) & .926--.929 & .468--.474 & .434--.438 \\
 & stopped (3) & .941--.946 & .491--.501 & .463--.474 \\
\midrule
OlympiadB. & base & .842 & .145 & .122 \\
 & GRPO (42/1234) & .880/.873 & .187/.191 & .164/.166 \\
 & fixed-EMA (3) & .896--.901 & .208--.211 & .187--.189 \\
 & stopped (3) & .912--.918 & .222--.225 & .202--.206 \\
\midrule
Minerva & GRPO (42/1234) & .820/.813 & .136/.134 & .111/.109 \\
 & fixed-EMA (3) & .859--.865 & .160--.168 & .137--.145 \\
 & stopped (3) & .884--.899 & .170--.182 & .150--.161 \\
\bottomrule
\end{tabular}
\caption{Benchmark pass@1 factorized as answered rate (a boxed
answer was extracted) $\times$ accuracy among answered samples (2048-token
cap). An unanswered sample either hit the cap or ended without a boxed
answer; the stored records do not distinguish the two. Ranges are over
seeds 42/1234/2718.}
\label{tab:app-answered}
\end{table}

\paragraph{The benchmark gain is not only an answer-rate effect.}
Pass@1 factorizes as answered rate $\times$ accuracy among answered
samples (Table~\ref{tab:app-answered}). Both factors rise from GRPO to
fixed-EMA to stopped-sum at every seed, on MATH500, OlympiadBench and
Minerva. A pure decoding-regime effect (fewer truncations or more boxed
answers at 2048 tokens) would raise only the first factor. Holding the
answered rate at GRPO's value, the rise in accuracy among answered
samples alone accounts for about $70\%$ of the seed-42 MATH500 gain
($.059$ of $.081$).

\begin{table*}[t]
\centering\footnotesize
\setlength{\tabcolsep}{4pt}
\begin{tabular}{llcccccc}
\toprule
 & & \multicolumn{3}{c}{validation, sampled} & \multicolumn{3}{c}{test, sampled} \\
\cmidrule(lr){3-5}\cmidrule(lr){6-8}
split & arm (seeds) & acc. & length & trunc. & acc. & length & trunc. \\
\midrule
GSM8K & GRPO (42) & .794 & 359 & .040 & .672 & 376 & .044 \\
 & GRPO (1234) & .748 & 369 & .056 & .712 & 364 & .044 \\
 & fixed-EMA (42/1234/2718) & .804--.814 & 339--351 & .014--.022 & .694--.706 & 354--365 & .018--.030 \\
 & stopped-sum (42/1234/2718) & .798--.830 & 348--351 & .010--.016 & .666--.744 & 359--365 & .010--.022 \\
\midrule
MATH L3--5 & GRPO (42) & .560 & 655 & .220 & .490 & 660 & .254 \\
 & stopped-sum (42) & .560 & 627 & .194 & .482 & 649 & .234 \\
 & stopped-sum (1234) & .558 & 631 & .202 & .512 & 656 & .228 \\
 & stopped-sum (2718) & .570 & 644 & .214 & .554 & 618 & .152 \\
\bottomrule
\end{tabular}
\caption{Validation and test splits under the training decoder
(1024-token cap), sampled mode: accuracy / mean completion length
(tokens) / truncation rate. No fixed-EMA run exists on MATH.}
\label{tab:app-devlen}
\end{table*}

\paragraph{Validation/test parity is not produced by truncation.} Under the
training decoder, mean completion lengths are similar across arms, and
the sampled-mode truncation rate is \emph{lower} for both
predictable-baseline arms than for GRPO (Table~\ref{tab:app-devlen}).

\paragraph{What is not measured.} The trainer does not log policy
entropy, and we have not run a temperature sweep. A decoding-regime
component of the MATH500 gain therefore cannot be excluded; we state
this as a limitation.

\subsection{C.8\ Benchmark results by initial difficulty}
We bin each benchmark problem by the base model's pass count out of 32
samples under the benchmark protocol: 0 (never solved by the base),
1--4, 5--8, 9--16, and 17--32. The cut points are the rounded quartiles
of the solved problems' counts. Table~\ref{tab:app-bins} reports
seed-averaged pass@1/pass@32 and the seed-paired stopped-sum $-$ GRPO
contrast (seeds 42/1234; problem bootstrap within the bin).

\begin{table}[h]
\centering\scriptsize
\setlength{\tabcolsep}{3pt}
\begin{tabular}{lrccc}
\toprule
bin & $n$ & GRPO & stopped & $\Delta$p@1 / $\Delta$p@32 \\
\midrule
\multicolumn{5}{l}{\emph{MATH500}}\\
0 & 58 & .026/.397 & .033/.414 & $+.004$ / $+.017$ \\
1--4 & 88 & .118/.920 & .165/.917 & $+.044^*$ / $-.006$ \\
5--8 & 95 & .337/1.00 & .418/1.00 & $+.078^*$ / $.000$ \\
9--16 & 204 & .539/1.00 & .664/1.00 & $+.126^*$ / $.000$ \\
17--32 & 55 & .673/1.00 & .787/1.00 & $+.116^*$ / $.000$ \\
\multicolumn{5}{l}{\emph{OlympiadBench}}\\
0 & 232 & .009/.172 & .012/.211 & $+.003^*$ / $+.050^*$ \\
1--4 & 163 & .092/.764 & .121/.826 & $+.026^*$ / $+.058^*$ \\
5--8 & 72 & .293/1.00 & .358/.995 & $+.072^*$ / $-.007$ \\
9--16 & 99 & .491/1.00 & .596/1.00 & $+.104^*$ / $.000$ \\
17--32 & 15 & .616/1.00 & .734/1.00 & $+.123^*$ / $.000$ \\
\bottomrule
\end{tabular}
\caption{Pass@1/pass@32 by base-model difficulty bin (stopped-sum:
mean over seeds 42/1234/2718; GRPO: 42/1234). $^*$: 95\% bootstrap CI
of the seed-paired contrast excludes 0.}
\label{tab:app-bins}
\end{table}

On MATH500 and OlympiadBench, stopped-sum's pass@32 is not
significantly below GRPO's in any bin. On OlympiadBench it is
significantly higher in the two hardest bins ($+.050$, $+.058$). The
pass@1 gains are largest on problems the base model already solves
often: on MATH500 they rise from $+.004$ (not significant) on
never-solved problems to $+.126/+.116$ in the two easiest bins. On
MATH500 at pass@32, the three arms keep $97.5$--$98.6\%$ of the
problems the base model solves and newly solve $39.7$--$46.6\%$ of the
58 it never solves (GRPO $.397$,
stopped-sum $.397$--$.431$, fixed-EMA $.431$--$.466$). On AIME24
($n{=}30$), stopped-sum's pass@32 relative to GRPO is $-.167$ at seed 42
but $.000$ at seed 1234. We report both seeds. With 22 of its 30
problems never solved by the base model, AIME24 cannot resolve a
coverage difference at this scale.
\endgroup

\section{D.\ The Objective Dial in Detail}

The dial pair holds the sampling mechanism fixed: two runs with the
\emph{identical} stopped sampler, identical hard 30k generated budget,
identical schedule, and identical seed, differing in nothing but
the predictable $1/w_{c,B}(\hat p)$ advantage reweight (dial theorem).
In principle this reweight changes the objective's shape. In practice
the realized multiplier is nearly constant (p10/p90 $= .086/.124$, D.1),
so it acts mainly as a global rescaling of the reward term relative to
the unscaled KL term (D.2). The unscaled dial experiment is therefore
primarily a finding about gradient scale and effective regularization,
not a test of the log-odds shape. The scale-matched dial (D.2) is the
relevant shape comparison: at matched scale the uniform and log-odds
objectives are within $0.0/1.4$ pp sampled accuracy on one seed, and
this experiment does not show that either shape is better.

\begin{table}[h]
\centering\small\setlength{\tabcolsep}{4pt}
\begin{tabular}{lcccc}
\toprule
 & val-g & val-s & test-g & test-s \\
\midrule
logit (stopped-sum, 30k) & .840 & .830 & .712 & .726 \\
uniform dial (30k)       & .816 & .740 & .666 & .608 \\
scale-matched dial (30k) & .814 & .830 & .740 & .712 \\
\midrule
$\Delta$ (uniform $-$ logit) & $-.024$ & $-.090$ & $-.046$ & $-.118$ \\
$\Delta$ (scale-m.\ $-$ logit) & $-.026$ & $.000$ & $+.028$ & $-.014$ \\
\bottomrule
\end{tabular}
\caption{Objective dial at matched compute. The unscaled uniform
reweighting costs $9.0$/$11.8$ pp sampled accuracy, almost entirely
through the \emph{global scale} of the reward term relative to the
unscaled KL penalty; at matched scale the gap is $0.0$/$1.4$ pp. The
global scale of the reweighting, not the objective shape, carries the
gap ($\hat p$ diagnostics: D.1; scale: D.2). The
scale-matched run uses a 750-step horizon (Table~\ref{tab:app-sched}).}
\label{tab:app-dial}
\end{table}

Per-difficulty-bin, the two arms \emph{allocate} compute almost
identically: the sampler is shared, and the uniform arm even spends
slightly more in the hard bins (late-third allocation to the
never-solved bin: $3.3\%$ vs $2.6\%$) because its weaker policy leaves
more groups unmixed. The logit arm shows a larger hard-bin
matched-prompt reward delta ($+0.18$ vs.\ $+0.14$ at equal budget).
Because the realized multiplier is nearly constant across prompts
(D.1), this per-bin difference reflects the global scale of the update
(D.2) rather than a difficulty-specific reweighting, and we do not
interpret it as evidence for the log-odds shape. The uniform-dial arm
also lands below plain GRPO ($0.740/0.608$ vs $0.794/0.672$ sampled),
although both target approximately the mean objective. One might
attribute this to the added estimation variance of plug-in reweighting
(the Jensen-inflation proposition below), but D.2 shows that the
deficit traces almost entirely to the global-scale
channel: the scale-matched dial exceeds GRPO on both sampled splits.

\subsection{D.1\ Per-prompt $\hat p$ diagnostics (exact EMA replay)}
The dial reads a per-prompt EMA $\hat p_s$ ($\alpha = 0.1$) whose state
machine is, per training step: (1) read the previous EMA or, for a
prompt not yet seen, the running global mean; (2) freeze that value for
the current group; (3) generate the group; (4) compute the update using
the frozen value in the baseline and dial multiplier; (5) update the
EMA afterward. Reads never see the current group, which is what
predictability requires. On a prompt's first presentation the EMA
initializes to that group's observed mean reward (up to $B{=}24$
rollouts), not to a fixed constant. Replaying this machine exactly over
the dial run's trace: $3{,}146$ group presentations cover $2{,}000$
prompts ($854$ seen once, $1{,}146$ twice, none three or more times),
so $63.6\%$ of reads are served by the global prior and the rest by a
one-group-old EMA. We report a \emph{proxy discrepancy}
$|\hat p_{\text{read}} - \bar r_{\text{grp}}|$ against the concurrent
group mean, itself a noisy $\le 24$-rollout observation of $p_s$
rather than the true success rate: mean $0.217$, median $0.207$. The quantity
the update consumes is $1/w_{c,B}(\hat p)$, bounded in
$[1/B, 1/c] = [0.042, 0.125]$ with no clipping in the code path
(realized $p10/p50/p90$ quantiles $0.086/0.122/0.124$). Its relative
proxy discrepancy,
$|1/w(\hat p_{\text{read}}) - 1/w(\bar r_{\text{grp}})| \,/\,
(1/w(\bar r_{\text{grp}}))$, is $8.5\%$ at the median ($22.5\%$
mean). By base-difficulty bin the median is $8.4\%$ on mid-range
prompts ($n{=}2{,}580$ presentations), $9.2\%$ on the hard band
($n{=}544$), and $42.7\%$ on the small easy tail ($n{=}22$):
empirically modest over the central difficulty range and concentrated
in the tails. Boundedness rules out catastrophic weight error but does
not by itself make the multiplier's absolute scale innocuous; that
is D.2's subject.

\subsection{D.2\ Gradient scale and effective regularization}
The dial multiplier changes not only the weight \emph{shape} but the
\emph{global scale} of the reward-gradient term: the stopped arm's
expected reward gradient is $w_{8,24}(p)\grad p$ with $w \in [8,24]$,
while the dial arm's is approximately $\grad p$. The KL term is not
rescaled, and AdamW is approximately invariant to a common rescaling of
the total loss, so suppressing only the reward term acts, to first
approximation, like multiplying the effective KL coefficient by the
mean suppressed weight. Measured on the seed-42 pair (post-warmup
steps $\ge 50$): pre-clip gradient norm $.0347$ (stopped) vs.\ $.0055$
(dial), a $6.3\times$ ratio, at similar per-token KL
($.0019$ vs.\ $.0013$); gradient clipping binds in neither arm
(max-norm $.5$, clip fraction $.000$), eliminating clipping as a
confound. The observed dial gap therefore decomposes as weight-shape
effect $+$ plug-in error (D.1) $+$ global-scale/optimization effect.
The main text therefore attributes the unscaled gap primarily to the
global-scale channel, not to weight shape. To separate the last
term, a \emph{scale-matched} dial multiplies by $C/w_{8,24}(\hat p)$
with $C = 8.81$ fixed before training, the mean initial stopped-sum
weight over the seed-42 training split at base difficulty (median
$8.19$, RMS $9.02$), leaving the implied objective unchanged up to
an irrelevant global constant while restoring the initial
reward-to-KL ratio. The result is decisive: the scale-matched dial
reaches 0.814/0.830 validation and 0.740/0.712 test accuracy in
greedy/sampled modes, closing the unscaled dial's 9.0/11.8 pp sampled
deficit to 0.0/1.4 pp and exceeding GRPO on both sampled splits. The
dial deficit therefore traces almost entirely to the global-scale and
effective-regularization channel; weight shape and plug-in noise
together contribute at most 1.4 pp in this setting, and the stopped
construction's advantage over GRPO persists under the uniform
objective at matched scale. This supports the stopped construction,
not the superiority of the log-odds objective. Two caveats apply. The
scale-matched run is a single seed. It also uses a 750-step cosine
horizon, against 470 for the seed-42 stopped-sum reference
(Table~\ref{tab:app-sched}). The source of its gain over GRPO is not
isolated: C.6 shows that the predictable keep-all baseline alone
accounts for most of the validation/test gain.

\section{E.\ Measurement Studies}

\subsection{E.1\ Stopping-rule field test}
Reconstructing all $3{,}360$ per-prompt groups from the wave-1
stopped-sum trace: every group size lies in $\{8,16,24\}$ with zero
stopping-rule violations, and on the near-base slice (first 5k
rollouts) the empirical $\E[N]$ per difficulty bin matches the capped
closed form within $3$--$10\%$ across all informative bins
(ratios $0.91$--$1.03$); $\Var(N)$ tracks its closed form likewise.

\subsection{E.2\ Realized budget allocation by difficulty}
Joining every wave-1 rollout to its a-priori 32-draw difficulty bin
($100\%$ join rate): in the late third of training, stopped-sum
allocates $2.7\%$ of its generated rollouts to the never-solved bin vs
GRPO's $1.0\%$, and its hard-bin share grows as easy prompts saturate;
DAPO-DS allocates $0.3$--$0.5\%$ there (its refill \emph{selects away}
from degenerate groups, precisely the composition effect of the
neutrality proposition); RA-balance's hard-bin share \emph{falls}
($24.8\%\!\to\!20.3\%$) as forced balance grows costlier.

\subsection{E.3\ A caution on per-bin learning deltas}
Naive early-vs-late per-bin reward deltas are dominated by population
shift: under adaptive sampling the two windows contain nearly disjoint
prompt sets (for RA-balance, exactly disjoint), and the pooled delta is
a composition artifact: in our data it even reversed the arm
ordering. All per-bin learning comparisons therefore use
\emph{matched prompts}: only prompts present in both windows enter,
each contributing its within-prompt change, averaged unweighted. At
matched prompts the per-bin training-reward gains are statistically
comparable across arms on GSM8K; the allocation differences of E.2 pay
off at held-out evaluation, not as extra per-prompt training gain.

\subsection{E.4\ Baseline-variance field test}
On real training groups, the empirical variance of the stopped
advantage-sum under candidate predictable baselines matches the exact
second-moment identities of the main text; the cross term vanishes at
$b = 1-p$ as predicted, and the empirical optimum tracks the
variance-optimal predictable baseline across difficulty bins.

\subsection{E.5\ MATH L3--5 allocation by difficulty}
Joining every training rollout of the three MATH arms to its base
difficulty bin (raw $k/32$ from the Qwen scoring pass; zero join
misses) reproduces the allocation signature of
Figure~1b on the harder distribution:

\begin{table}[h]
\centering\footnotesize
\setlength{\tabcolsep}{4pt}
\begin{tabular}{lccc}
\toprule
 & hard ($\hat p \le .25$) & mid & easy ($\hat p > .625$) \\
\midrule
GRPO & .351 & .501 & .148 \\
RA-balance$^{\dagger}$ & .335 & .515 & .151 \\
Stopped-sum & \textbf{.411} & .435 & .154 \\
\bottomrule
\end{tabular}
\caption{Late-third share of rollouts by pooled difficulty band, MATH
L3--5 arms. Stopping keeps buying the hard band on the harder
distribution too ($+6.0$ pp over GRPO), and its hard share
\emph{declines} from $.446$ (full run) to $.411$ as the never-solved
tail saturates its cap, the $W_{c,B}$ soft ceiling in action.
$^{\dagger}$RA-balance shares are of its \emph{trained} (post-downsample)
rollouts; keep-all arms train on all generated rollouts.}
\label{tab:app-mathbins}
\end{table}

\section{F.\ Reproducibility Notes (Protocol Pitfalls)}

We document four pitfalls that materially changed numbers during
development; each is controlled in the final protocol.

\paragraph{F.1\ Silent sampler defaults.} A generation config that
leaves top-$k$ unset is back-filled to top-$k{=}50$ by the inference
library, silently truncating the sampling distribution the evaluation
claims to use. Our harness disables top-$k$ explicitly and asserts the
merged configuration. Similarly, the base model's generation config
lists only the end-of-text token; without adding the end-of-turn token,
generations run past the answer and a later hallucinated
\verb|\boxed{}| can overwrite the scored answer (the scorer extracts
the \emph{last} boxed expression).

\paragraph{F.2\ Completion-cap comparability.} The completion cap is
part of the protocol: at cap 512, $\sim$40\% of this model's
completions truncate and score zero, inflating stopped-group costs by
$1.5$--$2\times$ and shifting all accuracies. All arms and both
settings use cap 1024 (evaluation uses 2048). On MATH L3--5, 32--39\%
of \emph{base-policy} completions still truncate at 1024; this affects
every arm identically and is disclosed here.

\paragraph{F.3\ Budget accounting.} Matched-budget claims must count
\emph{generated} rollouts before any downsampling: counting trained
rollouts under-counts for downsampling/refill arms by up to
$2.8\times$ (RA-balance trains on $45\%$ of what it generates).
Step-count sizing is unreliable because rollouts/step drifts with the
policy; the hard generated-rollout cap of A.4 is exact.

\paragraph{F.4\ Evaluation hygiene.} The benchmark harness validates
every resumed row against the current dataset and configuration
(fingerprint check), computes pass@$k$ only for $k \le n$, and
recomputes summaries from all rows on disk; comparisons are restricted
to identical problem subsets. Difficulty scoring and evaluation share
the training prompt template exactly.

\subsection{F.5\ An early-abort criterion for foreign-platform runs}
The Llama family check (Appendix~H) trained three full arms whose
training reward was flat from the first evaluation window; a smoke test
cannot detect flatness (ten steps cannot resolve a learning curve).
For future foreign-platform runs we adopt: check the training-reward
delta at $\sim$5k generated rollouts and abort the batch of arms if it
is within seed noise; this would have saved two-thirds of the (small)
cost of the family check.

\section{G.\ Deferred Proofs and Secondary Theory}

\subsection*{G.0\ Proofs of the main-paper results}

\paragraph{Proof of Stopped-sum unbiasedness (Lemma~1 of the main paper).}
\begin{proof}[Proof]
Condition on $b_s$ (predictable, hence independent of the current group's
randomness). The summands
$X_i = (r_i - b_s)\nabla\log\pi_\theta(\tau_i)$ are i.i.d.\ with
$\E[X_i] = \grad p_s$ by Eq.~(2) of the main paper and $\E\|X_i\| < \infty$ by
main-paper Assumption~1. Let
$\mathcal F_k = \sigma\big((\tau_1,r_1),\dots,(\tau_k,r_k),\,U\big)$ be the
filtration generated by the rollout--reward pairs and the independent
randomness $U$ (which includes $b_s$): the stopping rule reads only the
rewards, so $N$ is a stopping time for $(\mathcal F_k)$, each $X_k$ is
$\mathcal F_k$-measurable and independent of $\mathcal F_{k-1}$, and
$N \le B$ almost surely, so optional stopping applies with no further
integrability conditions. Wald's identity
\citep{wald1944}, applied coordinate-wise, gives
$\E[\sum_{i \le N} X_i] = \E[N]\,\E[X_1]$.
\end{proof}

\paragraph{Proof of Closed-form weights (Lemma~2).}
\begin{proof}[Proof]
$\E[N] = c\,\E[M\wedge M_{\max}] = c\sum_{m\ge 0}\Pr(M > m)$ and
$\Pr(M > m) = \Pr(\text{first } mc \text{ draws all equal}) = p^{mc}+a^{mc}$
for $m \ge 1$. The uncapped $c=1$ case: conditioning on the first draw,
$\E[N] = 1 + p/(1-p) + (1-p)/p = (1-q)/q$.
\end{proof}

\paragraph{Proof of Stop-at-mixed induces a capped log-odds objective (Theorem~1).}
\begin{proof}[Proof]
By main-paper Lemma~1, $\E[\widehat S_s] = w_{c,B}(p_s)\grad p_s$. For
$c=1$, $B=\infty$: $\int \big(\tfrac{1}{p(1-p)} - 1\big)dp
= \log\tfrac{p}{1-p} - p$, and apply the chain identity, Eq.~(6) of the main paper. For the capped form,
integrate the capped weight, Eq.~(5) of the main paper, term-by-term; at $c=1$ the series telescopes to
$\logit(p) - p + 1$, fixing the constant.
\end{proof}

\paragraph{Proof of the objective dial (Theorem~2).}
\begin{proof}[Proof]
$\widehat u_s$ is $\mathcal F_0$-measurable, so conditioning on
$\mathcal F_0$ (which fixes $b_s$ and $\widehat u_s$) and applying
Lemma~1's conditional form gives
$\E[\widehat u_s \widehat S_s \mid \mathcal F_0]
= \widehat u_s\, w_{c,B}(p_s)\,\grad p_s$; taking expectations yields
the identity. With $\widehat u_s = 1/w_{c,B}(\hat p_s)$,
$\E[\widehat u_s \widehat S_s]
= \E\!\big[w_{c,B}(p_s)/w_{c,B}(\hat p_s)\big]\grad p_s$, which
approaches $\grad p_s$ as $\hat p_s \to p_s$; the bias is controlled by
the estimation error of $\hat p_s$ (the map $x \mapsto 1/w_{c,B}(x)$ is
Lipschitz since $w_{c,B} \ge c$), with the inflation mechanism of
the Jensen-inflation proposition below when $\hat p_s$ is noisy.
\end{proof}

\paragraph{The exactly unbiased (higher-variance) dial.}
Use only each group's \emph{first chunk}, the $c$ rollouts drawn
unconditionally before any stopping decision, with the same
predictable baseline. This is a fixed-size i.i.d.\ estimator, exactly
unbiased for the uniform objective by Eq.~(2) of the main paper; it
discards the information carried by the remaining stopped rollouts and
therefore has strictly higher variance at matched generated compute,
which is why the plug-in dial is used in practice.

\paragraph{Proof of the scalar form (main-paper Proposition~1,
reward-adapted sampling).}
\begin{proof}[Proof]
Condition on $(N, r_{1:N}, U)$. Each event $\{N = n\}$ lies in
$\sigma(r_{1:n}, U)$, so given the rewards and $U$ the trajectories
$\tau_1, \dots, \tau_N$ remain independent, with $\tau_i$ distributed by
the reward-conditioned law $\mathcal L(\tau \mid r_i)$: continuation and
selection decisions never consult a trajectory beyond its reward.
Differentiating $p = \E[r(\tau)]$ under main-paper Assumption~1 (dominated
convergence for the $\nabla$--$\E$ interchange) gives the conditional
score identities
$\E[\nabla\log\pi(\tau)\mid r{=}1] = \grad p / p$ and
$\E[\nabla\log\pi(\tau)\mid r{=}0] = -\grad p / (1-p)$, i.e.\
$\E[\nabla\log\pi(\tau_i)\mid r_i] = \tfrac{r_i - p}{q}\,\grad p$. Hence
\[
\E\big[\widehat g_s \mid N, r_{1:N}, U\big]
= \Big(\tfrac1q \sum_{i \le N} c_i(r_{1:N}, U)\,(r_i - p)\Big)\grad p,
\]
and taking expectations yields
$\E[\widehat g_s] = q^{-1} \E[\sum_{i\le N} c_i (r_i - p)]\,\grad p$;
the exchange is dominated by $C N (\|\grad p\|/q + \E\|\nabla
\log\pi\|)$ with $\E[N] < \infty$, the same Wald-type domination as in
Lemma~1's proof.
Special cases: $N \equiv n$ recovers the coefficient-rule setting of
Theorem~3; $c_i = r_i - b_s$ with $b_s$ carried by $U$ recovers Lemma~1
(via $\E \sum_{i \le N}(r_i - p) = 0$); indicator coefficients give
selection and downsampling rules.
\end{proof}

\paragraph{Proof of Fixed-$n$ realizability (Theorem~3).}
\begin{proof}[Proof]
($\Rightarrow$) Fix $\theta$ with $p \in (0,1)$. By Fubini (bounded $c_i$,
integrable score, $U \perp \tau_{1:n}$) replace $c_i$ by
$\bar c_i(r) = \E_U[c_i(r,U)]$. The pairs $(\tau_i, r_i)$ are i.i.d., so
$\E[\nabla\log\pi(\tau_i) \mid r] = \E[\nabla\log\pi(\tau_i) \mid r_i]
= \tfrac{r_i - p}{q}\grad p$ (conditional score identities; dominated
convergence for the $\nabla$--$\E$ interchange). Hence
$\E[\widehat g_\theta] = \tfrac1q P(p)\,\grad p$ with
$P(p) = \sum_i \sum_r \bar c_i(r)(r_i - p)\,p^{|r|}(1-p)^{n-|r|}$, a
polynomial of degree $\le n+1$ as an algebraic identity in $p$. By
continuity $P(0) = P(1) = 0$ (each monomial carries $p^{|r|}$ with
$|r|\ge1$ or the factor $-p$ on $r = \mathbf 0$; symmetrically at $1$), so
$P = qR$ with $\deg R \le n-1$. If $\E[\widehat g_\theta] =
w(p(\theta))\grad p(\theta)$ for all $\theta$, then $w = R$ on the infinite
set $\mathcal P$.
($\Leftarrow$) For a Bernstein element $\Psi(p) = \E[\psi(r_{2:n})]$
(spanning degree $\le n-1$), take $c_1(r) = \psi(r_{2:n})\,r_1$,
$c_{i\ge2} = 0$: $\E[c_1(r)(r_1 - p)] = \Psi(p)\,q$.
\end{proof}

\paragraph{Scope and extensions of the realizability results (deferred
from the main text).}
\emph{Coverage of $\mathcal A_n$.} The class covers GRPO's
group-normalized advantage in its length-denormalized
(Dr.GRPO-aggregation) form with the $\varepsilon$-regularized
$1/(\hat\sigma+\varepsilon)$, DAPO's \emph{within-group} filtering,
reward-dependent downsampling of a fixed-size pool, and pass@$k$ reward
transforms \citep{walder2025pkpo}. Batch-level refill is outside
$\mathcal A_n$ because it changes the number of sampled groups; it is
handled by the two-level Wald theorem below.
\emph{Richness.} The condition excludes families with only finitely
many attainable success probabilities, on which any target weight can be
matched by polynomial interpolation; the logistic family
$p(\theta)=\sigma(\theta)$ suffices.
\emph{Excluded weights.} The weights $1/q$ (for $\logit(p)$),
$1/q-1$ (for $\logit(p)-p$, main-paper Theorem~1), and $1/p$ (for
$\log p$) are unbounded on $(0,1)$: after clearing denominators,
agreement with a polynomial on the infinite set $\mathcal P$ would give
a nonzero polynomial infinitely many roots. \emph{Capped weights
are realizable at fixed $n$.} The capped weight
$w_{c,B}(p) = c\,[1 + \sum_{m=1}^{B/c-1}(p^{mc} + a^{mc})]$ is a
polynomial of degree $B - c$. By Theorem~3 it is fixed-$n$ realizable
for $n \ge B - c + 1$: for the deployed $c{=}8$, $B{=}24$, degree 16 and
$n \ge 17$. The nonpolynomial boundary therefore applies only to the
uncapped family ($c{=}1$, $B{=}\infty$), which the capped rule
approaches as $B$ grows, with the required fixed $n$ growing like $B$.
For the capped method used in the experiments, the practical advantage
of stopping is compute allocation, not representational power. The
stopped sampler realizes $w_{8,24}$ at an expected cost of exactly
$w_{8,24}(p_s) \in [8,24]$ rollouts per prompt (11.3 on average in the
hard-cap run: $30{,}024$ rollouts over $2{,}656$ prompt presentations),
whereas a fixed-$n$ estimator needs $17$ for every prompt. The
sampler's expected compute is the weight. On Bernoulli bandits, where
the trajectory carries no information beyond its reward,
reward-measurability of the coefficients is without loss, so the
impossibility is intrinsic there rather than an artifact of the class.
\emph{Pass@$k$ converse.} The pass@$k$ weight $k(1-p)^{k-1}$ has degree
$k-1$ and is fixed-$n$ realizable iff $n \ge k$, which recovers the
PKPO estimator \citep{walder2025pkpo} in the binary-reward setting and
explains its $n \ge k$ requirement.
\emph{Exact realization of the log-objective.} The rule ``sample until
the first success'' has $N \sim \mathrm{Geom}(p)$, so
$\E[N \mid p] = 1/p$, and by main-paper Lemma~1 the keep-all stopped
sum with a predictable baseline is exactly unbiased for
$\grad\,\E_s[\log p_s]$ whenever $\E_s[1/p_s] < \infty$, the
log-objective that \citet{reinforceada2025} target via downsampling and
plug-in $1/\hat p$ reweighting. Symmetrically, first-failure gives
$\E[N \mid p] = 1/(1-p)$ and realizes $-\log(1-p)$.

\paragraph{Proof of Theorem~\ref{thm:twolevel-app} (unbiased dynamic batch assembly).}
\begin{proof}[Proof]
Condition on $\mathcal F_0$: baselines become constants, the
$X_j = \widehat S_{s_j}$ are i.i.d.\ with conditional mean
$\mu = \E_s[w_{c,B}(p_s)\grad p_s]$, independent of $\mathcal F_0$
since predictable baselines cancel from the conditional mean
(main-paper Lemma~1). With
$\mathcal G_j = \mathcal F_0 \vee \sigma(\text{groups } \le j)$:
$X_j$ is $\mathcal G_j$-measurable and $\{T \ge j\} \in
\sigma(R_1,\dots,R_{j-1}) \subseteq \mathcal G_{j-1}$. Conditional Wald
gives $\E[\sum_{j \le T} X_j \mid \mathcal F_0] = \E[T \mid \mathcal F_0]\,
\mu$ (integrability by the cap, $\le N_{\max}\E\|X_1\|$); integrate and use
that $\mu$ is constant.
\end{proof}

The following sections give the full statements and proofs of results
the main paper references by name only (Jensen inflation of plug-in
weights, Reinforce-Ada's pool-mean bias, second moments, baselines under
stopping, and beyond-binary rewards). Numbering is self-contained within
this appendix.

\subsection{Exact second-moment theory}\label{sec:second}

Throughout, uncapped $c=1$; capped/chunked versions are the analogous finite
sums. Let $\mu = \grad p$, $X_i = (r_i - b)\nabla\log\pi(\tau_i)$,
$M_n = \sum_{i \le n}(X_i - \mu)$, $w = (1-q)/q$.

\begin{lemma}\label{lem:varn}
$\displaystyle \E[N^2] = \frac{2 - 5q - q^2}{q^2}$, hence
$\displaystyle \Var(N) = \frac{1 - 3q - 2q^2}{q^2}$.
\end{lemma}
\begin{proof}
Condition on the first draw: $N = 1 + \mathrm{Geom}(a)$ w.p.\ $p$ and
$1 + \mathrm{Geom}(p)$ w.p.\ $a$; use
$\E[\mathrm{Geom}(\vartheta)^2] = (2-\vartheta)/\vartheta^2$ and the
symmetric-function identities $p^3 + a^3 = 1 - 3q$,
$p^4 + a^4 = 1 - 4q + 2q^2$.
\end{proof}

\begin{lemma}[Exact cross term]\label{lem:cross}
$\displaystyle
\E\big[\langle M_N, \mu\rangle (N - w)\big]
= \|\mu\|^2\,\frac{(a - b)(2p-1)}{q^2}$.
\end{lemma}
\begin{proof}
Let $Y_i = \langle X_i,\mu\rangle - \|\mu\|^2$ (i.i.d., mean zero). Since
$\E[\sum_{i\le N} Y_i] = 0$ (Wald), the target equals
$\E[N \sum_{i \le N} Y_i]
= \sum_{i,j}\E[Y_i \mathbb 1\{N \ge i\}\mathbb 1\{N \ge j\}]$ via
$N = \sum_j \mathbb 1\{N \ge j\}$. For $j \le i$ the factor
$\mathbb 1\{N\ge i\}$ is $\mathcal F_{i-1}$-measurable and
$Y_i \perp \mathcal F_{i-1}$, so those terms vanish. For $j > i$,
$\{N \ge j\}$ is the event that the first $j-1$ draws are all equal, whence
$\E[Y_i \mathbb 1\{N \ge j\}] = y_1 p^{j-1} + y_0 a^{j-1}$ with
$y_1 = \|\mu\|^2(\tfrac{1-b}{p} - 1)$,
$y_0 = \|\mu\|^2(\tfrac{b}{a} - 1)$ (by the conditional score identities).
Summing the geometric series
$\sum_i \sum_{j>i} p^{j-1} = p/a^2$ and simplifying with
$(\tfrac{1-b}{p}-1)p = a - b$:
$y_1 \tfrac{p}{a^2} + y_0 \tfrac{a}{p^2}
= \|\mu\|^2 (a-b)\big(\tfrac{1}{a^2} - \tfrac{1}{p^2}\big)
= \|\mu\|^2 (a-b)(2p-1)/q^2$.
\end{proof}

\begin{remark}
The choice $b = 1 - p$ (the failure rate) cancels the cross term
identically; $b = p$ makes it negative (helping the MSE). This is a
theory-derived baseline-selection rule, ablated in
the ablation subsection of the main paper.
\end{remark}

\begin{theorem}[Exact MSE; matched-compute corollary]\label{thm:mse}
With Wald's second identity
$\E\|M_N\|^2 = \E[N]\,\mathrm{tr}\,\Sigma_X$,
\begin{equation}
\begin{aligned}
\mathrm{MSE}\Big(\frac{S_N}{w}\Big)
&= \frac{1}{w^2}\Big[
w\,\mathrm{tr}\,\Sigma_X + \Var(N)\|\mu\|^2\\
&\qquad + 2\|\mu\|^2\frac{(a-b)(2p-1)}{q^2}\Big],
\end{aligned}
\end{equation}
and against the idealized fixed-$G$ keep-all estimator at matched expected
compute $G = w$,
\begin{equation}
\frac{\mathrm{MSE}_{\mathrm{stopped}}}{\mathrm{MSE}_{\mathrm{fixed}}}
= 1 + \frac{\Var(N)\|\mu\|^2 + 2\,\mathrm{Cross}}{w\,\mathrm{tr}\,\Sigma_X}
\;\xrightarrow{\ \mu \to 0\ }\; 1 .
\end{equation}
\end{theorem}

Near stationarity, adaptive stopping is \emph{free}: identical MSE per
rollout, plus exact objective weights and near-total group informativeness.
The price away from stationarity is explicit and bounded.

\begin{proposition}[Plug-in weights are Jensen-inflated]\label{prop:jensen}
$w(p) = 1/q - 1$ is strictly convex on $(0,1)$, so any fixed-$G$ scheme
targeting the log-odds objective via a plug-in $w(\hat p)$ with a
nondegenerate unbiased $\hat p$ satisfies $\E[w(\hat p)] > w(p)$, with
inflation $\approx \tfrac12 w''(p)\Var(\hat p) = \Theta(1/(q^3 G))$,
exploding precisely at the tails the objective emphasizes. Sampling-realized
weights ($w = \E[N]$) carry zero weight-estimation error.
\end{proposition}

\emph{Boundary remark.} With a finite-sample $\hat p$ that can hit
$\{0,1\}$ (e.g.\ $\hat p = \bar r_G$), the \emph{unregularized} plug-in has
$\E[w(\hat p)] = \infty$; every practical pipeline therefore clips or
smooths (Reinforce-Ada v3 caps the weight at $2B$). The proposition and its
Taylor form apply to the clipped/interior estimator, where the stated
inflation is the leading term; clipping trades the infinite mass for a
deterministic bias toward uniform weighting at the extremes; either way,
the plug-in weight is not the realized weight.

\subsection{Baselines under stopping: an exact bias identity and the optimal
predictable baseline}\label{sec:baselines}

Which baselines survive optional stopping? Let $N$ be any stopping rule
adapted to the reward filtration with $w = \E[N] < \infty$; assume
$\E\|\nabla\log\pi\| < \infty$ and that the pairs $(\tau_i, r_i)$ are
i.i.d.\ with each reward a function of its own trajectory (per-rollout
verifier noise is fine; noise shared across rollouts is not). Let
$\beta = \beta(r_{1:N})$ be any bounded function of the group's rewards
(``predictable'' means independent of the current group's reward vector),
and $D := \sum_{i\le N}(r_i - p)$.

\paragraph{Implementation note (theory vs.\ deployed baseline).} The
variance-optimal predictable choice derived in this subsection is
$b = 1-\hat p$. The trainer used for \emph{every} run in this paper
instead implements $b_s = \hat p_s$ (a per-prompt EMA with a running
global-mean fallback; see the algorithm notes in G.6). Both are
predictable, hence exactly unbiased by main-paper Lemma~1; the choice
affects variance only, and the replay measurements of E.4 quantify the
difference on real training groups. We state this explicitly to avoid
ambiguity: $1-\hat p$ is the theoretical optimum, not the deployed
baseline.

\begin{theorem}[Exact bias identity]\label{thm:biasid}
$\displaystyle
\E\Big[\sum_{i\le N}(r_i - \beta)\nabla\log\pi(\tau_i)\Big]
= \Big(w(p) - \frac{\E[\beta D]}{q}\Big)\grad p .$
\end{theorem}
\begin{proof}
Absolute convergence: Wald applied to $\|\nabla\log\pi(\tau_i)\|$ (using
$\{N \ge i\} \in \sigma(r_{1:i-1})$, independent of $\tau_i$) bounds
$\E[|\beta|\sum_{i\le N}\|\nabla\log\pi(\tau_i)\|] \le \|\beta\|_\infty\,
w\,\E\|\nabla\log\pi\|$, licensing Fubini. The $\beta$-free part is Wald
with $X_i = r_i\nabla\log\pi(\tau_i)$, $\E[X_i] = \grad p$. For the
$\beta$ part, decompose over $\{N = n\}$: $\mathbb 1\{N{=}n\}\beta(r_{1:n})$
is $\sigma(r_{1:n})$-measurable and, for $i \le n$,
$\E[\nabla\log\pi(\tau_i) \mid r_{1:n}] = \E[\nabla\log\pi(\tau_i) \mid r_i]
= \tfrac{r_i-p}{q}\grad p$ uniformly in $n$ (i.i.d.\ pairs); summing gives
$\tfrac1q \E[\beta D]\grad p$.
\end{proof}

Since $\E[D] = 0$, the bias factor is $-\mathrm{Cov}(\beta, D)/q$: every
baseline's bias funnels through one covariance. Consequently, at each
$\theta$ with $\grad p \ne 0$, \emph{$\beta$ is unbiased at $\theta$ iff
$\E_{p(\theta)}[\beta D] = 0$}, an orthogonality condition of which
predictability is the natural sufficient case but \emph{not} a necessary
one: under uncapped stop-at-mixed, $D(2,1) = D(2,0) = 1-2p$ with equal
masses, so the group-dependent baseline $\beta = \pm1$ on the two length-2
sequences (0 otherwise) is exactly unbiased at every $p$. (For
stop-at-mixed the pointwise condition globalizes by analyticity since
the series has $O(n)$ coefficients, but we do not claim this for general
adapted rules.) The in-group mean, by contrast, has
$\mathrm{Cov}(\bar r_N, D) > 0$, and Theorem~\ref{thm:biasid} turns its
measured $12\%$ signal loss (main-paper synthetic experiments) into a formula.

\begin{theorem}[Variance-optimal predictable baseline]\label{thm:bstar}
For the uncapped $c{=}1$ stop-at-mixed rule (the setting of
Theorem~\ref{thm:mse}; the cross term is rule-specific), among predictable
constants the MSE of $S_N/w$ is strictly convex in $b$ (given
$p g_1 + a g_0 > 0$, i.e.\ a not-a.s.-zero score) with unique minimizer
\[
\begin{aligned}
b^{*}
&= \frac{p\,g_1 + \|\mu\|^2(2p-1)/\big(q(1-q)\big)}
{p\,g_1 + a\,g_0},\\
g_r &:= \E\big[\|\nabla\log\pi\|^2 \,\big|\, r\big].
\end{aligned}
\]
The first term is the classical score-weighted optimal baseline
$\E[r\|s\|^2]/\E[\|s\|^2]$; the second is an explicit stopping correction
absent from fixed-$n$ theory. In the Bernoulli model the classical part
equals $1-p$, precisely the cross-term-cancelling baseline of
Lemma~\ref{lem:cross}, and
$b^{*}_{\mathrm{toy}} = (1-p) + \tfrac{2p-1}{1-q}$, with the symmetry
$b^*(p) + b^*(1-p) = 1$ and $b^* \in (0,1)$ for all $p$ (by
$\|\mu\|^2 \le p^2 g_1$ and $\|\mu\|^2 \le a^2 g_0$). Practically: $g_1,
g_0$ are loggable score-norm statistics; $b = 1 - \hat p$ is the
recommended simple default, $b^*$ the tuned option (ablated in
the ablation subsection of the main paper).
\end{theorem}

\subsection{Reinforce-Ada's finite-sample bias}\label{sec:rabias}

The latest Reinforce-Ada revision \citep{reinforceada2025} adopts a
transformed objective $\E_s[f(p_s)]$ and implements the weighting by
downsampling each adaptive pool to a balanced group and reweighting by a
plug-in $1/\hat p$. Proposition~\ref{prop:jensen} already covers the plug-in
step. Here we quantify the downsampling-plus-pool-baseline step. Model the
RA-balance procedure: sample until both classes have $\ge G/2$
members, set the baseline to the pool mean $\bar r$, downsample to
$G/2 + G/2$.

\begin{proposition}\label{prop:rabias}
Scores are conditionally independent of stopping and downsampling given the
class labels, so
$\E[\widehat S_{RA}]
= \tfrac G2 \mu\,\big[(1-2q) + \delta(2p-1)\big]/q$
with $\delta = \E[\bar r_{\mathrm{pool}}] - p$; \emph{all} bias funnels
through the sequential-sampling bias $\delta$ of the pool mean. For
$p > \tfrac12$ the pool is $K = G/2$ failures plus
$M \sim \mathrm{NB}(K, p)$ successes and $\bar r = M/(M+K)$ is concave in
$M$; a second-order expansion gives
$\delta \approx -\tfrac{2q}{G}\,\mathrm{sgn}(2p-1)$, hence relative bias
\begin{equation}
-\,\frac{2q\,|2p-1|}{G\,(1-2q)} + O(G^{-2}),
\end{equation}
a systematic $\Theta(1/G)$ under-realization of its own implied weights,
pulling toward uniform weighting (verified within $0.1$--$0.4$ pp for
$p \in \{0.7, 0.9\}$; the one-sided-binding approximation overstates the
magnitude near $p = \tfrac12$, where symmetry drives $\delta \to 0$). On top
of the bias, downsampling discards
$\Theta\big(G\,|p-a|/\min(p,a)\big)$ paid rollouts per prompt; we measure a
$50\%$ discard rate at matched budget in the main paper's measurement subsection.
\end{proposition}

\subsection{Beyond binary rewards}\label{sec:beyond}

\begin{theorem}[General unbiasedness]\label{thm:general}
Main-paper Lemma~1 holds verbatim for any reward distribution with bounded
second moment and any adapted stopping rule with $\E[N] < \infty$. For a
finite reward alphabet with pmf $\pi = (\pi_1,\dots,\pi_K)$ and the rule
``stop at $\ge 2$ distinct values,''
$w_K(\pi) = c\big[1 + \sum_{m=1}^{B/c-1}\sum_k \pi_k^{mc}\big]
\to 1 + \sum_k \pi_k/(1-\pi_k)$,
recovering the capped weight, Eq.~(5) of the main paper, at $K = 2$.
\end{theorem}

\begin{proposition}[Alignment dichotomy]\label{prop:dichotomy}
A scalar implied objective exists iff the stopping statistic matches the
advantage statistic. (i) If the rule depends on outcomes only through a
binarization $\sigma(\tau)$ with $m(\theta) = \Pr(\sigma = 1)$ and the
advantage is $(\sigma_i - b)$, main-paper Theorem~1 holds verbatim for
$m$: e.g.\ the threshold rule at level $t$ with indicator advantages
optimizes $\E_s[\logit \Pr(r > t)]$, a logit-of-pass-rate family indexed by
$t$. (ii) With raw advantages and the distinct-values rule at $K \ge 3$, no
potential exists: writing $\partial_j w = 1/(1-\pi_j)^2$, integrability on
the simplex requires the cyclic condition
$\partial_j w\,(v_k - v_l) + \partial_k w\,(v_l - v_j)
+ \partial_l w\,(v_j - v_k) = 0$, which fails generically (witness
$\pi = (0.5, 0.3, 0.2)$, $v = (0, \tfrac12, 1)$: the sum is $-0.7404$).
The estimator still targets an explicitly characterized positive weighted
gradient field.
\end{proposition}

\begin{remark}[Where the pathology lives]
With atomless rewards, any two draws differ a.s.\ and rule
the stopping rule, Eq.~(3) of the main paper, fires at the first chunk: the zero-gradient
degenerate-group problem that DAPO, Reinforce-Ada, and our rule all address
is a \emph{discreteness artifact}, with severity governed by the reward atom
sizes, which explains why it is endemic to binary-verifier RLVR.
\end{remark}

\subsection*{G.5\ Refill neutrality: full scope conditions}
\emph{Scope (adversarially verified against the official implementation).}
The proposition requires: (i) \textbf{the filter statistic is a function of
the same per-rollout reward that enters the advantage}: satisfied for pure
rule-based binary reward (our setting), but \emph{violated by the official
DAPO recipe}, which filters on accuracy-variance while its advantages include
the overlong length penalty: unanimous-accuracy groups then carry nonzero
shaped-reward advantages, their discards are not zero, and a tilt returns via
$\E[X\mathbf 1_{M^c}] \ne 0$ (concentrated on hard prompts with long wrong
answers, where the penalty binds); (ii) an $\varepsilon$-regularized
advantage (verl uses $\varepsilon = 10^{-6}$) or a $0/0 := 0$ convention;
(iii) prompts i.i.d.\ with replacement, \emph{or} full-epoch
without-replacement consumption (in which case per-epoch neutrality is exact
and only truncated partial epochs bias); (iv) deterministic or Wald-handled
loss denominators: per-row token weights preserve $X\mathbf 1_{M^c} = 0$, so
the numerator cancellation holds verbatim under token-level losses, while the
batch-random total-token denominator adds an $O(1/K)$
composition-correlated ratio effect (a global scalar at leading order,
exact as $K \to \infty$). Two robustness notes: first-$K$ truncation of an
exchangeable retained stream (verl's batch-accumulate-and-truncate) equals
stop-at-$K$ in law, so the model is faithful to the implementation; and since
$A_i = 0$ on unanimous groups annihilates every clipped/dual-clipped
surrogate term at any $\theta$, the cancellation extends to minibatch-reuse
training, though the closed-form weight identification requires
main-paper Assumption~1.

\subsection*{G.6\ Algorithm (pseudo-code and implementation notes)}

\begin{algorithm}[t]
\caption{Stopped-group policy gradient (one prompt $s$; batch over prompts)}
\label{alg:sg}
\begin{algorithmic}[1]
\STATE read predictable baseline $b_s \leftarrow \hat p_s$ (per-prompt EMA;
prior: running global mean)
\STATE $P \leftarrow \emptyset$
\WHILE{$|P| < B$ \AND $P$ not mixed}
  \STATE draw $\min(c,\,B - |P|)$ rollouts from $\pi_\theta(\cdot|s)$;
  add to $P$
\ENDWHILE
\STATE contribute $\sum_{\tau_i \in P} (r_i - b_s)\,\nabla\log\pi_\theta(\tau_i)$
\hfill (\emph{all} rollouts; no discard)
\STATE optionally scale by $1 / w_{c,B}(\hat p_s)$
\hfill (main-paper Theorem~2: uniform-objective dial)
\STATE update $\hat p_s \leftarrow (1-\alpha)\hat p_s + \alpha\,\bar r_P$
\hfill (\emph{after} the read; preserves predictability)
\end{algorithmic}
\end{algorithm}

Implementation notes: each device micro-batch holds one unique prompt,
whose loss is a per-sequence token mean averaged over that prompt's kept
rollouts; the step loss is then the mean over prompts (via accumulation
and rank averaging); the exact form and its relation to the
theoretical sum are stated in G.8. Variable-size groups break
rank-uniform batch assumptions baked into standard trainers (a fixed-size NCCL all-gather on
per-row statistics deadlocks), fixed by variable-size-safe object gathers;
per-prompt EMAs are replayed from gathered group summaries identically on
every rank, with all reads preceding updates.

\subsection*{G.7\ Implied objectives of existing methods: derivations (deferred from the main text)}

\paragraph{Extended table.} Table~\ref{tab:atlas} in the main text keeps five
rows; the full set of binary-reward designs analyzed in this work is:

\begin{center}\footnotesize\setlength{\tabcolsep}{3pt}
\begin{tabular}{p{2.5cm}p{1.9cm}p{3.3cm}}
\toprule
method & implied weight $w(p)$ & implied objective \\
\midrule
REINFORCE, fixed $n$, predictable $b$, sum & $n$ & uniform $n\,p$ \\
GRPO without $1/\hat\sigma$ (Dr.GRPO aggregation) & $G-1$ & uniform
$(G-1)\,p$ \\
GRPO $1/(\hat\sigma+\varepsilon)$ normalization, sum &
$\E\big[\sum_i (r_i-\bar r)^2/(\hat\sigma+\varepsilon)\big]/q$ &
antiderivative of a degree-$\le G{-}1$ polynomial (Theorem~3);
no elementary closed form (derivation below) \\
DAPO-style refill & $w_0(p)/\bar m(\theta)$ & relative weights
of the underlying estimator, up to the global factor $1/\bar m(\theta)$
(derivation below) \\
Reinforce-Ada balanced downsampling, idealized & $\tfrac G2(1/q-2)$ &
$\logit(p)-2p$ (derivation below) \\
plug-in reweight $u(\hat p)$ & targets any $w$ & biased for
nondegenerate $\hat p$ (Jensen-inflation proposition) \\
first-success stopping & $1/p$ & $\log p$ (G.0 scope paragraph) \\
first-failure stopping & $1/(1-p)$ & $-\log(1-p)$ \\
Stopped-sum (uncapped, $c{=}1$) & $1/q-1$ & $\logit(p)-p$ \\
Stopped-sum (capped) & $w_{c,B}$, Eq.~(5) of the main paper &
$W_{c,B}$ (soft-saturating logit) \\
pass@$k$ transform, fixed $n \ge k$ & $k(1-p)^{k-1}$ & $1-(1-p)^k$ \\
\bottomrule
\end{tabular}
\end{center}

One-line derivations for the elementary rows: REINFORCE and group-mean
sums follow from linearity and the score identity, Eq.~(2) of the main
paper ($\E[\sum_i (r_i-b)\nabla\log\pi_i] = n\,\grad p$ for
predictable $b$; centering costs one degree of freedom, giving $G-1$);
first-success and first-failure are geometric stopping times with
$\E[N] = 1/p$ and $1/(1-p)$ plus main-paper Lemma~1; the pass@$k$ row
is the chain rule applied to $1-(1-p)^k$. The remaining rows are derived
in full below and in the second-moment and pool-mean-bias sections.
All rows are stated for the summed estimator under matched-policy
sampling (main-paper Assumption~1). The deployed losses additionally
apply token-mean and per-group-mean normalizations (G.8), and the
deployed sampler is tempered and truncated (G.8), so the table
characterizes estimators, not the deployed training systems.

\paragraph{GRPO with $1/(\hat\sigma+\varepsilon)$.} The
naive weight $(G-1)\,\E[1/(\hat\sigma+\varepsilon)]$ would treat
$\hat\sigma$ as independent of the centered rewards, which it is not.
The exact weight follows from main-paper
Proposition~1 with the reward-measurable coefficients
$c_i = (r_i - \bar r)/(\hat\sigma + \varepsilon)$. Using
$\sum_i (r_i - \bar r)(r_i - p) = \sum_i (r_i - \bar r)^2$,
\[
w_{\mathrm{GRPO}}(p) = \frac{1}{q}\,
\E\Big[\frac{\sum_i (r_i - \bar r)^2}{\hat\sigma + \varepsilon}\Big].
\]
This is an exact implied weight. It is a reward-measurable fixed-$G$
coefficient rule, so by Theorem~3 it is a polynomial of degree
$\le G-1$, computable by enumerating the $G+1$ success counts. With
$\hat\sigma$ the within-group (population) standard deviation and
$\varepsilon \to 0$,
$\sum_i (r_i-\bar r)^2 = G\hat\sigma^2$, so
$w_{\mathrm{GRPO}} \approx G\,\E[\hat\sigma]/q$. Without the
denominator, the same calculation gives $(G-1)q/q = G-1$, the
group-mean row.

\paragraph{DAPO-style refill preserves relative prompt weights
(refill neutrality) (full derivation).}
Let $X$ be a fixed-$G$ group estimator with in-group-mean centering (with
or without $\hat\sigma+\epsilon$ normalization), $M$ the event that the
group is mixed, and $m(p) = \Pr(M) = 1 - p^G - a^G$ with $a = 1-p$. Since
$X\mathbf 1_{M^c} = 0$ pointwise, $\E[X \mid p, M] = \E[X \mid p]/m(p)$.
Model DAPO-style refill as: draw prompts i.i.d.\ from $\mathcal D$ (with
$\bar m = \E_{\mathcal D}[m] > 0$ and $\E\|X\| < \infty$), retain mixed
groups, stop at $K$ retained. This is rejection sampling: the acceptance
indicator is a function of each draw alone, so the joint law factorizes
and the $K$ retained draws are i.i.d.\ from the conditional law
(equivalently, Wald over the $T$ attempts with $\E[T] = K/\bar m$ gives
the same total, since discards are zero). Each retained draw then has
expectation
\[
\begin{aligned}
\sum_s \frac{\mathcal D(s)\,m(p_s)}{\bar m}\cdot
\frac{\E[X \mid p_s]}{m(p_s)}
&= \frac{1}{\bar m}\,
\E_{s\sim\mathcal D}\big[\E[X \mid p_s]\big],\\
\bar m &= \E_{\mathcal D}[m(p_s)]:
\end{aligned}
\]
the $m(p_s)$ cancels. Under every natural normalization (sum of retained;
mean over $K$; sum over attempted prompts; per rollout) the implied
per-prompt weight is that of the underlying fixed-$G$ estimator,
unchanged, times the global scalar $1/\bar m$. The retained-batch
composition does shift toward mid-difficulty ($\propto m$), but the
conditional per-group gradient shifts by exactly the inverse. By
contrast, filtering under a \emph{predictable} baseline $b$, where
unanimous groups carry nonzero gradient, genuinely tilts:
\[
\E[X_b\mathbf 1_{M}\mid p]
= G\big[1 - (1-b)\,p^{G-1} - b\,a^{G-1}\big]\grad p,
\]
a baseline-dependent dip (not a vanishing) at the tails. Verified by
exact $2^G$ enumeration and a $1.2{\times}10^6$-group simulation of the
full refill procedure (Section~E); scope conditions in G.5.

\emph{What ``neutral'' means here.} The result is neutrality of the
\emph{relative} prompt weights and of the instantaneous expected
reward-gradient direction. The factor $1/\bar m(\theta)$ is global but
depends on the policy: in our DAPO-DS run, $23\%$ of generated groups
were discarded, so $1/\bar m \approx 1.30$. A policy-dependent scalar
times $\grad J$ is not in general the gradient of $J$. It also changes
the reward term's scale relative to the KL penalty, and hence the
optimizer dynamics. We therefore claim neither that refill leaves the
reward-to-KL balance unchanged nor that it leaves the training
trajectory unchanged. Refill neutrality should
be read in this restricted sense.

\paragraph{Capped-retry behavior in the implementation.}
The trainer's \texttt{dapo\_ds} arm retries a degenerate slot at most
three times (\texttt{dapo\_max\_retry} $= 3$), each retry replacing
the prompt and resampling a fresh fixed-$G$ group, with every generated
rollout, including discarded degenerate groups, charged to the
slot's budget. If the third retry is still degenerate, the last group
is \emph{retained}: its centered advantages are identically zero, so
it contributes no gradient, and the batch denominator (a fixed count of
prompt slots per step) is unchanged. The neutrality argument applies
verbatim under this cap: the retry rule is a bounded stopping time on
group attempts, degenerate attempts contribute zero, and retained mixed
groups carry the same conditional gradients as in the derivation above.

\paragraph{Reinforce-Ada balanced downsampling, idealized (derivation).}
Force the trained group to exactly $G/2$ successes and $G/2$ failures
with baseline equal to the true $p$. Using
$\E[\nabla\log\pi \mid r{=}1] = \grad p / p$ and
$\E[\nabla\log\pi \mid r{=}0] = -\grad p / (1-p)$,
\[
\E[\widehat S_{\mathrm{RA}}]
= \frac G2\,\grad p\,\Big[\frac{(1-p)^2 + p^2}{q}\Big]
= \frac G2\,\Big(\frac 1q - 2\Big)\grad p,
\]
whose antiderivative is $\logit(p) - 2p$, the log-odds family. The
finite-sample procedure does not attain it (the pool-mean bias
subsection above).

\paragraph{Unbiased dynamic batch assembly (two-level Wald; full
statement).}
\begin{theorem}[Unbiased dynamic batch assembly]\label{thm:twolevel-app}
Let $\mathcal F_0$ be the batch-start $\sigma$-field, including the
baseline state, \emph{frozen from batch start to batch end}; prompts
$(s_j) \overset{iid}\sim \mathcal D$ independent of $\mathcal F_0$; and
let $T$ be a stopping time measurable w.r.t.\ the batch's group
\emph{reward outcomes} (e.g.\ ``first $M$ mixed groups'', capped at
$N_{\max}$ prompts). Then
$\E\big[\sum_{j=1}^{T} \widehat S_{s_j}\big]
= \E[T]\;\grad\,\E_{s}\big[W_{c,B}(p_s)\big]$.
\end{theorem}
Batch-level stopping affects only the global scalar $\E[T]$ (absorbed by
the learning rate, or removed by a predictable estimate), \emph{not} the
per-prompt weighting: two applications of Wald compose: rollout-level
stopping sets the objective, prompt-level stopping sets the batch
composition, and neither introduces bias. Under in-group-mean baselines
the discards are exactly zero and standard DAPO already preserves
relative prompt weights (G.7 above); the theorem extends the guarantee to
keep-all batch assembly under \emph{predictable} baselines, where naive
discarding would tilt. Three usage caveats: unbiasedness holds for the
\emph{unnormalized} sum only (renormalizing by realized counts re-tilts,
and dividing by the random $T$ is biased at finite $M$); $T$ must depend
on reward outcomes only; and the naive ``i.i.d.\,+\,Wald'' argument
fails without the frozen-baseline conditioning.

\subsection*{G.8\ Implementation correspondence: the deployed loss and
the theoretical estimator}

The theory is stated for the trajectory-score sum
$\widehat S_s = \sum_{i \le N_s} (r_{s,i} - b_s)\,
\nabla\log\pi_\theta(\tau_{s,i})$, normalized per prompt. The
deployed trainer (TRL GRPO harness) optimizes, per unique prompt $s$
(one per device micro-batch),
\[
\begin{aligned}
\mathcal L_s
= -\frac{1}{N_s} \sum_{i=1}^{N_s}
\Big[ &(r_{s,i} - b_s)\,\frac{1}{|\tau_{s,i}|}
\sum_{t} \log\pi_\theta(a_{s,i,t} \mid \cdot) \\
&\;-\; \beta\,\overline{\mathrm{KL}}_{s,i} \Big],
\end{aligned}
\]
with the step loss the mean of $\mathcal L_s$ over prompts (gradient
accumulation and rank averaging divide by constants). Reading the
override directly: the importance ratio is identically one (the policy
is differentiated against its own detached log-probabilities; one
on-policy update per generation batch), so the gradient of the reward
term is $(r_{s,i}-b_s)\,|\tau_{s,i}|^{-1}\nabla\log\pi(\tau_{s,i})$
per rollout; no PPO clipping exists in this code path; the KL penalty is
a per-token estimate aggregated identically; gradient clipping never
binds in practice (D.2). Two deviations from the theoretical form
therefore remain: the per-sequence factor $|\tau_{s,i}|^{-1}$ (GRPO's
token mean) and the per-group factor $N_s^{-1}$.

\paragraph{What remains exact.} Let
$X_i = (r_i - b_s)\,|\tau_i|^{-1}\nabla\log\pi_\theta(\tau_i)$;
$X_i$ is measurable with respect to the rollout--reward filtration of the
Lemma-1 proof, and the stopping rule reads only rewards, so Wald applies
verbatim: the \emph{unnormalized numerator} admits the exact
stopping-time factorization
$\E[\sum_{i \le N} X_i] = w_{c,B}(p_s)\,\E[X_1]$, where
$\E[X_1] = \grad\,\E[(r-b_s)/|\tau|]$ is a length-normalized reward
gradient. Expected \emph{compute} allocation is likewise exact and
measured: $\E[N_s] = w_{c,B}(p_s)$ (E.2, E.5). Refill neutrality is
aggregation-agnostic (the pointwise-zero argument of G.7 applies to any
per-group statistic), and every arm shares the identical aggregation, so
all cross-arm comparisons are aggregation-controlled.

\paragraph{What is not exact for the deployed update.} The deployed
loss divides each prompt's numerator by its own $N_s$, which is
reward-coupled. Conditional on a realized group, $N_s^{-1}$ is a common
scalar across that prompt's contributions; in expectation it introduces
a \emph{self-normalized correction}:
$\E[N^{-1}\sum_{i\le N} X_i] \ne \E[N]^{-1}\,
\E[\sum_{i\le N} X_i]$ in general. Consequently the deployed expected
gradient does \emph{not} carry the weight $w_{c,B}(p_s)$ exactly, and
statements of the form ``the deployed expected gradient has exactly
weight $\E[N_s]$'' would be incorrect; the exact-objective theorems
(Theorems~1--2) are statements about the estimator $\widehat S_s$,
equivalently the token-sum aggregation (Dr.GRPO form) with
per-prompt normalization, not about the deployed harness composite.
The main paper's empirical claims compare arms under the shared deployed
aggregation; its exactness claims are estimator-level and are validated
by the synthetic exactness suite and the allocation measurements.

\paragraph{Summary: which claims hold for the deployed update.}
\emph{Exact for the deployed trainer:} the expected compute
$\E[N_s] = w_{c,B}(p_s)$, a property of the sampler, measured on the
deployed arm (E.1--E.2); the Wald factorization of the unnormalized
numerator; and refill neutrality of relative weights, which does not
depend on the aggregation. \emph{Exact only for the estimator
$\widehat S_s$}, i.e.\ the exact-aggregation arm: the implied weight
$w_{c,B}(p)$, the implied objective $W_{c,B}$ (Theorem~1), and the
objective dial (Theorem~2). The deployed update divides by the
reward-coupled $N_s$. Its expected gradient is the exact reweighting of
class-conditional score means given below. That reweighting does not
carry $w_{c,B}(p_s)$ and in general admits no scalar potential.

\paragraph{Sampler versus differentiated policy.} Main-paper
Assumption~1 takes rollouts from the policy $\pi_\theta$ whose
log-probabilities are differentiated. Training instead samples at
temperature $0.8$ with top-$p$ $0.9$ and top-$k$ $50$, while the loss
uses the untempered $\log\pi_\theta$. The sampling law is therefore
$\tilde\pi_\theta \ne \pi_\theta$, and the score identity behind
Lemma~1 and Theorems~1--2 does not hold for the deployed gradient as
written. Three statements remain valid. First, the stopping rule reads
only rewards, so the expected compute is $w_{c,B}(\tilde p_s)$, with
$\tilde p_s$ the \emph{sampler's} success rate, and the allocation
measurements of E.1--E.2 are of this quantity. Second, the
estimator-level theorems apply to an implementation that differentiates
the sampling distribution (e.g.\ $\log\tilde\pi_\theta$ at the training
temperature without truncation). Third, every arm in this paper uses the
identical sampler and loss, so cross-arm comparisons are controlled for
this mismatch. The aggregation-robustness arm below tests normalization
only, not this sampler mismatch. We do not claim that the deployed
gradient optimizes the derived objective. A run with matched-policy
sampling has not been performed.

\paragraph{Deployed update: exact form.} The deployed expected update
is nonetheless exactly characterizable, so the correspondence is
two-sided rather than a one-way disclosure. Let
$\tilde s(\tau) = |\tau|^{-1}\nabla\log\pi_\theta(\tau)$,
$\mu_r(\theta) = \E[\tilde s(\tau) \mid r]$ for $r \in \{0,1\}$,
and $\rho_{c,B}(p) = \E[S_N/N]$ the expected within-group success
fraction under the stopping rule, where $S_N$ counts successes. Because
the rollout--reward pairs are i.i.d.\ and $N$ is reward-measurable,

$\E[\tilde s(\tau_i) \mid r_{1:N}] = \mu_{r_i}$, and
\[
\begin{aligned}
\E\Big[\tfrac{1}{N}\textstyle\sum_{i \le N}(r_i - b_s)\,
\tilde s(\tau_i)\Big]
&= (1-b_s)\,\rho_{c,B}(p_s)\,\mu_1(\theta) \\
&\quad\;-\; b_s\,\bigl(1-\rho_{c,B}(p_s)\bigr)\,\mu_0(\theta),
\end{aligned}
\]
with $p\,\mu_1 = \grad\,\E[r/|\tau|]$ and
$(1-p)\,\mu_0 = \grad\,\E[(1-r)/|\tau|]$ by the score identity.
The fraction $\rho_{c,B}$ is computable by the same enumeration as
Lemma~2; for the uncapped $c=1$ rule, conditioning on the first draw
gives the closed form
\[
\rho_{1,\infty}(p)
= p \;-\; \frac{a}{p}\bigl(-\ln a - p\bigr)
\;+\; \frac{p}{a}\bigl(-\ln p - a\bigr),
\quad a = 1-p,
\]
verified to Monte-Carlo precision (simulation script released with the
code). The deployed update is therefore an exact, computable
reweighting of the class-conditional length-normalized score means; it
does not integrate to a single scalar potential in $p$ alone, which is
precisely why the exact-objective theorems are stated for the
estimator, where that potential form holds.

\paragraph{Aggregation-robustness arm.} A stopped-sum run under the
exact-sum aggregation (trajectory token sums over the constant
generation budget, no per-group mean; trainer flag
\texttt{--loss\_agg sum\_const}) tests whether the conclusions are
robust to this distinction. They are: at seed 42 under the identical
hard-30k protocol, the exact-sum form reaches 0.834/0.810
validation and 0.712/0.720 test accuracy (greedy/sampled), against the
deployed form's 0.840/0.830 and 0.712/0.726, that is, within 2 pp
throughout with identical test-greedy, and it preserves the
stopped-sum advantage over GRPO (0.794 validation-sampled, 0.672
test-sampled) under both aggregations. This supports the
robustness of the seed-42 comparisons to the aggregation; it does not
show that the two aggregations optimize the same objective. Two
caveats: the arm is a single seed, and it uses a 750-step cosine horizon
against 470 for the deployed seed-42 run
(Table~\ref{tab:app-sched}).

\section{H.\ Family Check: Llama-3.2-3B-Instruct on MATH L3--5}

\paragraph{Protocol.} An exact mirror of the MATH validation block
(Appendix~A): three arms (GRPO, RA-balance, stopped-sum), uncurated
L3--5 pool, seed 42, 1024-token cap, hard 30k generated-rollout cap,
identical trainer stack: \emph{only the model family changes}. Llama
requires an instruction-tuned checkpoint (the base model does not emit
parseable answers under any convention we probed), one generic change
to evaluation stopping (the end-of-turn token set is taken from the
tokenizer and the model's generation config rather than hardcoded), and
nothing else. Base-policy difficulty on this pool: mean
$\hat p = .568$, saturated $13.1\%$.

\begin{table}[h]
\centering\footnotesize
\setlength{\tabcolsep}{3pt}
\begin{tabular}{lcccc}
\toprule
 & \multicolumn{2}{c}{val} & \multicolumn{2}{c}{test} \\
\cmidrule(lr){2-3}\cmidrule(lr){4-5}
Arm & greedy & sampled & greedy & sampled \\
\midrule
Base (pre-RL) & .662 & .570 & .356 & .310 \\
GRPO & .694 & .648 & .358 & .352 \\
RA-balance & .680 & .612 & .386 & .334 \\
Stopped-sum & .650 & .594 & .356 & .322 \\
\bottomrule
\end{tabular}
\caption{Llama-3.2-3B-Instruct, MATH L3--5, all arms within $0.2\%$ of
the 30k cap. Movements are small and split-inconsistent; see text.}
\label{tab:app-llama}
\end{table}

\paragraph{Result: RLVR has little traction here, and the estimator
mechanics still behave as predicted.} Training reward is \emph{flat}
for every arm over the full 30k budget (GRPO $.601 \to .605$;
RA-balance $.532 \to .534$; stopped-sum $.573 \to .569$): the policy
barely moves under RLVR on an instruction-tuned model anchored to its
own reference, consistent with the base-vs-instruct scoping literature
cited in the main text. Evaluation movements are correspondingly small
(at most $+7.8$ pp) and \emph{inconsistent across splits}: GRPO
best on validation, RA-balance best on test-greedy, every arm within a
few points of base on test, which is ordering noise rather than a
transferable ranking; format accuracy improves for all arms ($+1$ to $+8$ pp),
indicating the reachable improvement is largely format repair. The
estimator-level predictions, by contrast, transfer cleanly: the stopped
sampler mixes and stops as the closed form prescribes (13.5
rollouts/prompt, $76\%$ mixed), and RA-balance reproduces its
oversampling signature (20.4 rollouts/prompt generated to train 8).
We read this as a boundary of the frame, stated in the main text:
sampling designs choose the objective; they do not create learning
capacity, and estimator choice is second-order exactly where the
update does no work. Accuracy-level family transfer requires base
models with headroom (for Llama, a format-priming stage) and is left
open. The family check is therefore inconclusive for estimator
comparisons. The accuracy results of this paper are for
Qwen2.5-Math-1.5B only, and we make no claim about other model
families.

\end{document}